\documentclass[]{bytedance}
\usepackage[toc,page,header]{appendix}

\usepackage{minitoc}
\usepackage{amsfonts}
\usepackage{amssymb}
\usepackage{tabularx}
\usepackage{listings}
\usepackage{xcolor}
\usepackage{cancel}

\usepackage{multirow}
\usepackage{tabulary,multirow,xspace}
\usepackage{fixmath,mathtools,nicefrac,mmstyle}
\usepackage{subcaption}
\usepackage{caption}
\usepackage{wrapfig} % for wrapfigure
\usepackage[misc]{ifsym} % to use \Letter
\usepackage{colortbl}
\usepackage{xcolor}
\usepackage{wrapfig}
\usepackage{multicol}
\usepackage[most]{tcolorbox}
\usepackage{pifont}

\definecolor{codegreen}{rgb}{0,0.6,0}
\definecolor{codegray}{rgb}{0.5,0.5,0.5}
\definecolor{codepurple}{rgb}{0.58,0,0.82}
\definecolor{backcolour}{rgb}{0.95,0.95,0.92}
\definecolor{boxblue}{RGB}{57,89,163}
\definecolor{boxbluebg}{RGB}{230,237,250} 

\lstdefinestyle{mystyle}{
    backgroundcolor=\color{backcolour},   
    commentstyle=\color{codegreen},
    keywordstyle=\color{magenta},
    numberstyle=\tiny\color{codegray},
    stringstyle=\color{codepurple},
    basicstyle=\ttfamily\footnotesize,
    breakatwhitespace=false,         
    breaklines=true,                 
    captionpos=b,                    
    keepspaces=true,                 
    numbers=none,                    
    numbersep=5pt,                  
    showspaces=false,                
    showstringspaces=false,
    showtabs=false,                  
    tabsize=2
}
\definecolor{mygray1}{gray}{.95}
\definecolor{mygray2}{gray}{.9}
\definecolor{mygray3}{gray}{.95}
\usepackage{pifont}% http://ctan.org/pkg/pifont

\newlength\savewidth
\newcolumntype{x}[1]{>{\centering\arraybackslash}p{#1pt}}

\newcommand{\app}{\raise.17ex\hbox{$\scriptstyle\sim$}}

\usepackage{xcolor}
\usepackage{graphicx}
\usepackage{amssymb}
\usepackage{pifont}
\usepackage{floatrow}
\usepackage{amsmath} 
\usepackage{float}
\usepackage{wrapfig}
\usepackage{multirow}
\usepackage{tcolorbox}
\usepackage{listings}
\usepackage{listings}
\usepackage{float}

\definecolor{commentgreen}{rgb}{0.1, 0.4, 0.1}
\definecolor{keywordblue}{rgb}{0.1, 0.1, 0.7}
\definecolor{stringred}{rgb}{0.7, 0.1, 0.1}

\lstdefinestyle{mystyle}{
    commentstyle=\color{commentgreen},
    keywordstyle=\color{keywordblue},   
    stringstyle=\color{stringred},
    basicstyle=\ttfamily\scriptsize, 
    breaklines=true,
    keepspaces=true,
    showstringspaces=false,
    frame=none,                     
    language=Python, 
}

\newcommand{\name}{DofiAvatar}
\title{\name{}: Towards Cost-Efficient and Deployable Real-Time Avatar Generation}

\author{
\centerline{
AI Interaction Group, Douyin, ByteDance
} 
}

\abstract{
Recent advances in avatar generation have improved visual quality
and motion control, but real-time deployment remains computationally
expensive. To solve this problem, we present DofiAvatar, a multimodal framework that
combines strong generation quality with low deployment cost.
It supports audio-driven animation and text-guided motion across
real humans, virtual characters, and animals, with a 4-step
14B model for offline generation and a 5B model for real-time
streaming. Our training pipeline combines curated data, progressive
fine-tuning, and preference optimization to improve
visual fidelity and motion quality before distillation.
For streaming generation, Diffusion Forcing adaptation followed
by Rolling Forcing distillation enables few-step generation
with self-generated history. In addition, hardware-specific training and inference optimizations on Huawei Ascend accelerators further reduce resource requirements.
On a single Ascend 910B4, DofiAvatar-5B generates
$832{\times}480$ video at 24 FPS with a real-time factor of 0.85
and an estimated cost of \$0.005 per generated video minute.
This cost is 6--34 times lower than those of the evaluated
real-time configurations. Automatic and human evaluations on
public and in-house datasets demonstrate strong visual quality,
natural motion, and instruction following.
}

\date{\today}

\checkdata[Project Page]{\url{https://dofiavatar.github.io/}}

\begin{document}
\maketitle

\begin{figure}[ht]
  \centering
  \includegraphics[width=0.49\linewidth]{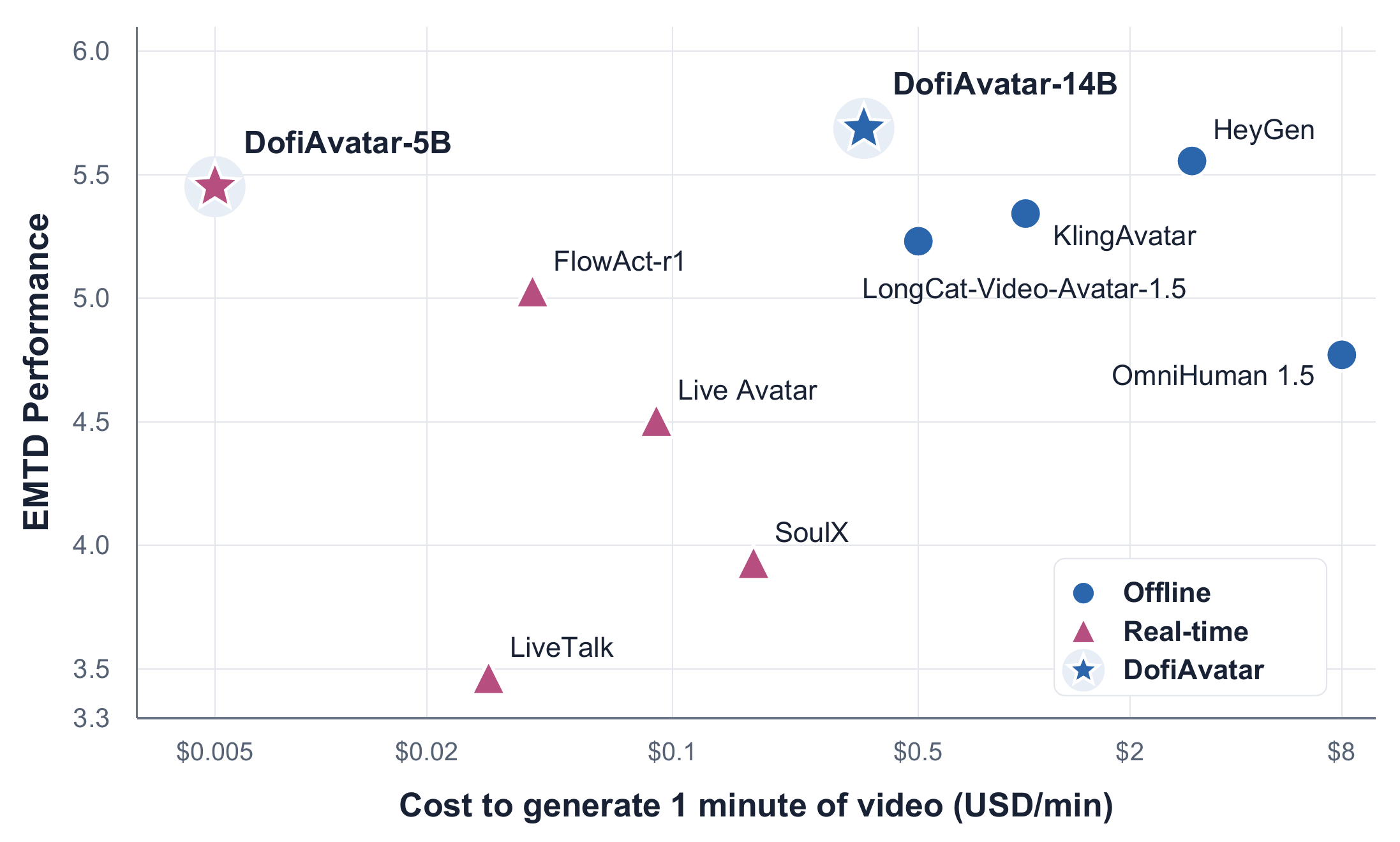}
  \hfill
  \includegraphics[width=0.5\linewidth]{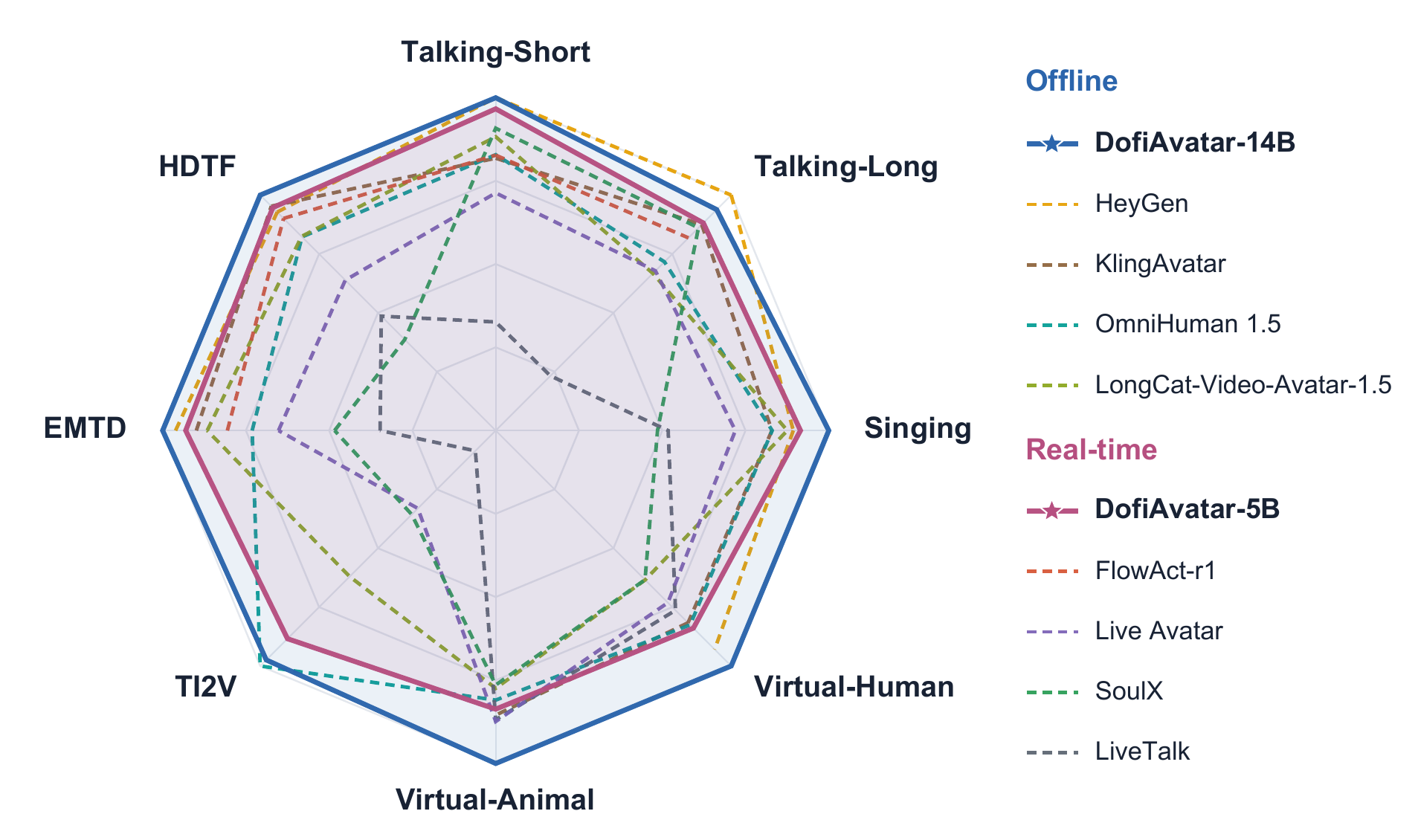}
  \caption{
\textbf{Generation quality and deployment cost of DofiAvatar and representative avatar methods.}
Left: EMTD Overall scores versus estimated cost. Methods closer to the upper-left corner offer a better quality--cost trade-off.
Right: Overall scores across seven speech-to-video (S2V) and one text-image-to-video (TI2V) evaluation sets.
}
  \label{fig:teaser}
\end{figure}

\section{Introduction}

\begin{figure}[htbp]
  \centering
  \includegraphics[width=0.93\textwidth]{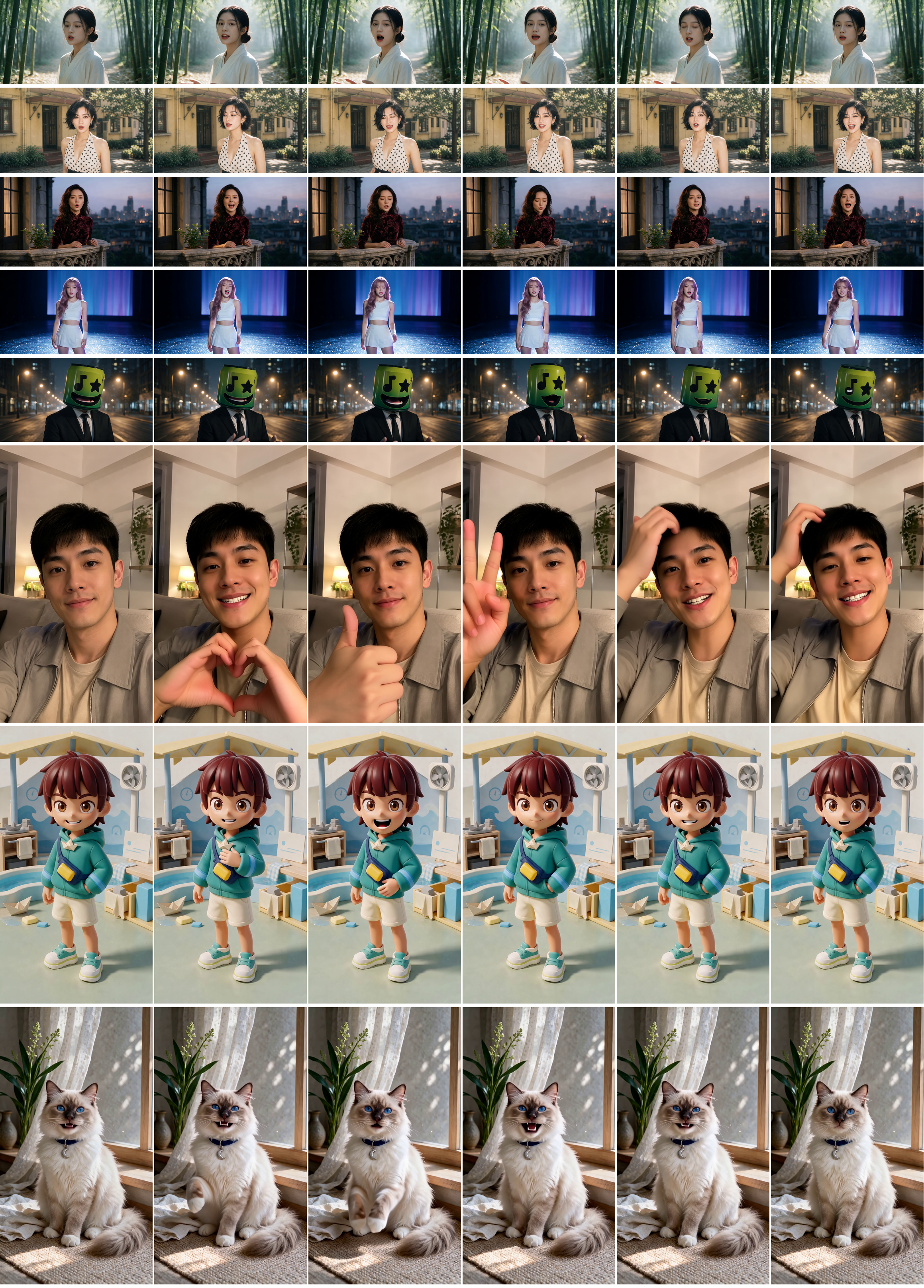}
  \caption{
\textbf{Examples of streaming DofiAvatar-5B at 720p resolution,
covering talking, singing, and text-guided motion across real humans,
virtual characters, and animals.}
}
  \label{fig:showcase}
\end{figure}

The rapid growth of user-generated content and rising expectations for natural, human-like engagement have created a growing demand for AI avatars that are visually convincing, controllable, and affordable to generate in real time. Avatar generation aims to meet this demand by producing character videos with natural expressions, synchronized speech, and coherent body movements.
Recent diffusion-based methods have substantially improved
generation quality, extending from talking portraits to full-body
animation controlled by audio and
text~\cite{lin2025omnihuman,jiang2025omnihuman15}, making avatars increasingly useful for content creation and human–AI interaction. However, generating convincing videos is only part of the requirement: real-time interactive applications must also provide low-latency responses at an affordable cost. As generation quality improves, reducing the cost of delivering that quality becomes an important step toward broader use.

This remains challenging for diffusion-based avatar models.
Large backbones and repeated denoising support detailed appearance
and expressive motion, but also require considerable computation.
Recent streaming methods reduce generation latency through
distillation and inference
optimization~\cite{chern2025livetalk,huang2025liveavatar,
shen2025soulxflashtalk,wang2026flowact}.
Nevertheless, real-time throughput can still require multiple
accelerators, increasing the cost of continuous operation.
Reducing model size or sampling steps can lower this cost, but
may also weaken visual detail, motion quality, and instruction
following. The practical challenge is therefore to make generation
both fast and inexpensive without losing the capabilities that
make avatars useful.

We present DofiAvatar, a multimodal avatar generation framework
designed to address this challenge. Built on the Wan 2.2 S2V~\cite{gao2025wans2v} architecture, DofiAvatar supports audio-driven animation and
text-guided motion across real humans and virtual characters.
We combine data curation, progressive fine-tuning, and targeted
preference optimization to improve visual fidelity and motion
quality before distillation. This provides a strong foundation
for reducing inference computation without relying on fewer
sampling steps alone. The resulting framework includes a
four-step 14B model for high-quality offline generation and a
5B model for real-time streaming.

For the streaming model, we use Diffusion Forcing adaptation \cite{chen2024diffusionforcing} followed by Rolling Forcing distillation \cite{liu2026rollingforcing} to learn continuous
generation with self-generated history. Neighboring chunks are
jointly refined within a rolling window to improve temporal
continuity. We further introduce instruction-aware future
positional anchoring, allowing requested actions to develop
across chunks without repeatedly pulling the character toward
the reference pose.
Most experiment runs are conducted on Huawei Ascend
accelerators, for which we optimize both training and inference.
These hardware-specific optimizations improve communication,
memory use, and operator execution, complementing the model
designs to support efficient training and low-cost deployment.

Figure~\ref{fig:teaser} shows the resulting performance and
deployment cost. On a single Ascend 910B4 accelerator,
DofiAvatar-5B generates $832{\times}480$ video at 24 FPS with
a real-time factor of 0.85. Its estimated cost is \$0.005 per
generated video minute, compared with \$0.03--\$0.17 for the
evaluated real-time configurations.
At the same time, DofiAvatar-5B leads the real-time group on most
evaluation benchmarks. With only four denoising steps,
DofiAvatar-14B also outperforms most evaluated offline methods
on most datasets, at an estimated cost of \$0.35 per generated
video minute. Results on public and in-house datasets demonstrate
strong performance across diverse generation settings, with
examples shown in Figure~\ref{fig:showcase}.
These results show that substantially lower deployment cost can be achieved together
with strong generation quality.

Our main contributions are:
\begin{itemize}
    \item We present DofiAvatar, a multimodal framework that
    supports high-quality offline and real-time avatar generation
    under audio and text control. We plan to release model weights and code to support further research and practical deployment.

    \item We combine quality-focused training, streaming
    distillation, and system optimizations to achieve real-time generation on a single Ascend accelerator at an estimated cost of \$0.005 per video minute.

    \item We conduct extensive automatic and human evaluations,
    together with inference and cost measurements, demonstrating
    strong generation performance at substantially lower
    deployment costs.
\end{itemize}

\section{Related Work}\label{sec:related_work}
\subsection{Streaming Video Generation}

Streaming video generation produces video incrementally, using
previously generated content to guide subsequent frames. Unlike
fixed-length clip generation, it requires low latency and temporal
continuity over extended durations. Training therefore needs to
reduce denoising computation while supporting continuous generation
from historical context.

To reduce denoising steps, existing methods commonly use
trajectory-based or distribution-matching objectives. Consistency
distillation, as used in VideoLCM~\cite{wang2023videolcm}, learns
consistent predictions along denoising trajectories. In contrast,
DMD~\cite{yin2024dmd} and DMD2~\cite{yin2024dmd2} align the
student's output distribution with the teacher's rather than
matching individual trajectories.

Beyond sampling efficiency, streaming requires changes to temporal
attention and training context. Bidirectional models such as the
Wan series~\cite{wan2025wan} attend to both past and future frames,
preventing direct autoregressive generation. To solve this problem, diffusion
Forcing~\cite{chen2024diffusionforcing} supports flexible temporal
conditioning through independently sampled noise levels, while
CausVid~\cite{yin2025causvid} distills a bidirectional teacher into
a few-step causal generator. However, models trained with
ground-truth history encounter their own imperfect outputs during
streaming inference, creating a mismatch that can amplify errors.
Self Forcing~\cite{huang2025selfforcing} addresses this gap by
training on self-generated history. Rolling
Forcing~\cite{liu2026rollingforcing} further limits error
propagation by jointly refining neighboring chunks through
bidirectional attention within a rolling window.

As streaming generation becomes more efficient, recent work
increasingly focuses on long-term consistency. Local continuity
alone is insufficient when errors accumulate and limited historical
context loses important appearance information.
LongLive~\cite{yang2025longlive} combines long-video training
with short-window attention and persistent frame anchors to
stabilize extended generation. However, fixed anchors can also
cause repeated returns to earlier content.
LoL~\cite{cui2026lol} studies this failure and introduces
multi-head RoPE perturbations to reduce it. These developments
highlight the need to preserve useful historical information
without overly constraining subsequent motion.

\subsection{Multimodal Avatar Generation}

Audio-driven avatar generation initially focused on animating
portraits, with lip synchronization, facial expression, and head
motion as its main goals. Diffusion-based methods such as
EMO~\cite{tian2024emo} and Loopy~\cite{jiang2025loopy} improve
expressive facial animation and temporal coherence, while
MoEE~\cite{liu2025moee} introduces multimodal emotion control.
These advances move portrait animation beyond synchronized
speech toward richer emotional expression, but natural avatar
behavior also requires coordinated body movements.

Extending generation to the whole body introduces the need to
coordinate gestures with speech and broader semantic conditions.
CyberHost~\cite{lin2025cyberhost} addresses audio-driven body
animation with attention to local motion quality, while
OmniHuman-1~\cite{lin2025omnihuman} uses mixed-condition training
to support varied body proportions and driving signals.
As video foundation models provide stronger motion priors,
the focus has further expanded from audio correspondence to
multimodal control. OmniAvatar~\cite{gan2025omniavatar} combines
audio-driven animation with text-based motion control, and
MultiTalk~\cite{kong2025multitalk} studies audio--person binding
in multi-character scenes. OmniHuman-1.5~\cite{jiang2025omnihuman15}
further uses semantic reasoning to guide context-aware actions.
Together, these methods broaden avatar generation from facial
animation to coordinated behavior guided by audio, text, and images.

This broader control also creates a need for continuous generation
that responds to incoming speech and instructions. Recent streaming methods therefore combine multimodal conditioning with
few-step generation and long-term identity preservation.
LiveTalk~\cite{chern2025livetalk} adapts on-policy distillation
to multimodal interactive generation, while Live
Avatar~\cite{huang2025liveavatar} combines streaming distillation
with timestep-level pipeline parallelism.
To maintain quality during continuous synthesis,
SoulX-FlashTalk~\cite{shen2025soulxflashtalk} introduces
self-correcting bidirectional distillation.
FlowAct-R1~\cite{wang2026flowact} further brings streaming
generation and full-body behavioral control into a shared
interactive framework. Building on this direction, DofiAvatar
combines audio-driven and text-guided generation with an emphasis
on real-time performance under lower deployment resource requirements.

\section{Data}\label{sec:data}
\subsection{Data Collection and Processing}
\begin{wrapfigure}{r}{0.48\textwidth}
  \centering
  \includegraphics[width=\linewidth]{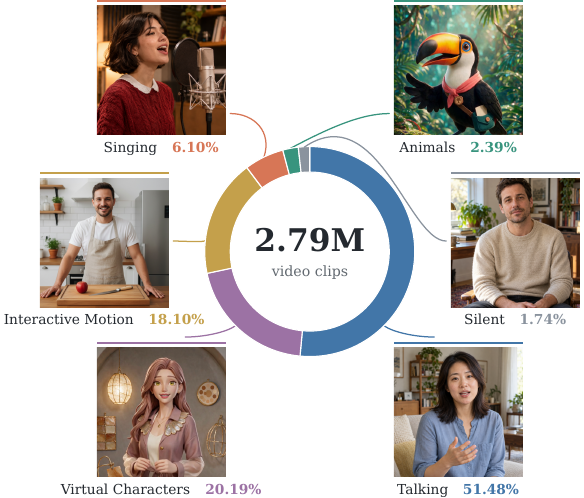}
  \caption{
  \textbf{Data composition and representative samples of the 6 data categories in DofiAvatar.}
  }
  \label{fig:data_distribution}
\end{wrapfigure}

Our internally curated training corpus contains approximately 8,000 hours of video. As shown in Figure~\ref{fig:data_distribution}, the corpus covers diverse subjects, visual styles, and motions, supporting both audio-driven animation and text-guided motion control.

\textbf{Human-Centric Talking Data.}
Human-centric talking videos form the foundation of our training corpus. These videos capture a wide range of lip movements, facial expressions, and gestures. We segment source videos into clips and assess visual quality, subject appearance, audio-visual synchronization, and motion quality. The retained clips are annotated with text prompts and keypoints to support audio-driven animation with coordinated facial and body movements.

\textbf{Singing Data.}
We complement talking videos with a dedicated collection of singing performances drawn primarily from music videos.
%, which captures sustained mouth movements, expressive facial changes, and body gestures during vocal performances. 
Candidate clips are screened for clear facial details, visible mouth movements, and consistent audio-visual alignment. We separate vocals from background music to obtain cleaner audio inputs and divide videos into clips at the boundaries of vocal phrases. The retained samples are paired with captions describing the performance, expressions, and gestures.
%extending audio-driven generation from speech to singing

\textbf{Virtual Character Data.}
To extend generation beyond real humans, we construct a diverse virtual character dataset spanning various visual styles and body proportions. The dataset combines animated videos, synthetic content, and videos produced by animating collected virtual character assets using 3D engines such as Unity. We adapt filtering to each source to remove geometric defects, repetitive behaviors, synchronization errors, and implausible interactions. Captions are standardized to describe character appearance, visual style, motion, and expression consistently across sources.

\textbf{Animal Data.}
We further include videos of real and virtual animals to broaden the range of supported subjects. These videos are mainly created by generating reference images and animating them with image-to-video models, including MiniMax H3 \cite{minimax2026h3} and Seedance \cite{seedance2026seedance}. We then remove samples with obvious structural defects, such as animals with human hands. The retained clips are paired with captions describing the animals' appearance and behavior.

\textbf{Interactive Motion and Text-Conditioned Data.}
To strengthen the connection between textual instructions and body motion, we select human-centric videos from our internally curated corpus. We focus on clips filmed from a fixed viewpoint that capture a diverse range of clearly articulated body movements. A vision-language model is used to assess interactions, motion richness, subject count, and visual distractions. For the retained clips, we replace generic captions with detailed descriptions of the observed actions and rewrite them as concise motion instructions, making the intended behavior explicit in the training conditions.

\textbf{Silent Data.}
Natural avatar behavior also includes moments without speech. We complement the speaking data with clips in which the mouth remains inactive, replacing their audio tracks with silence to remove unrelated speech, music, and background noise. These examples provides supervision for pauses and listening states without requiring the character to remain entirely still.

% \begin{figure}[t]
%   \centering
%   \includegraphics[width=0.5\textwidth]{fig/dataset_distribution_radial.pdf}
%   \caption{
% Data composition and representative illustrations of the 6 data categories in DofiAvatar.
% }
%   \label{fig:framework}
% \end{figure}

\begin{figure}[t]
  \centering
  \includegraphics[width=\textwidth]{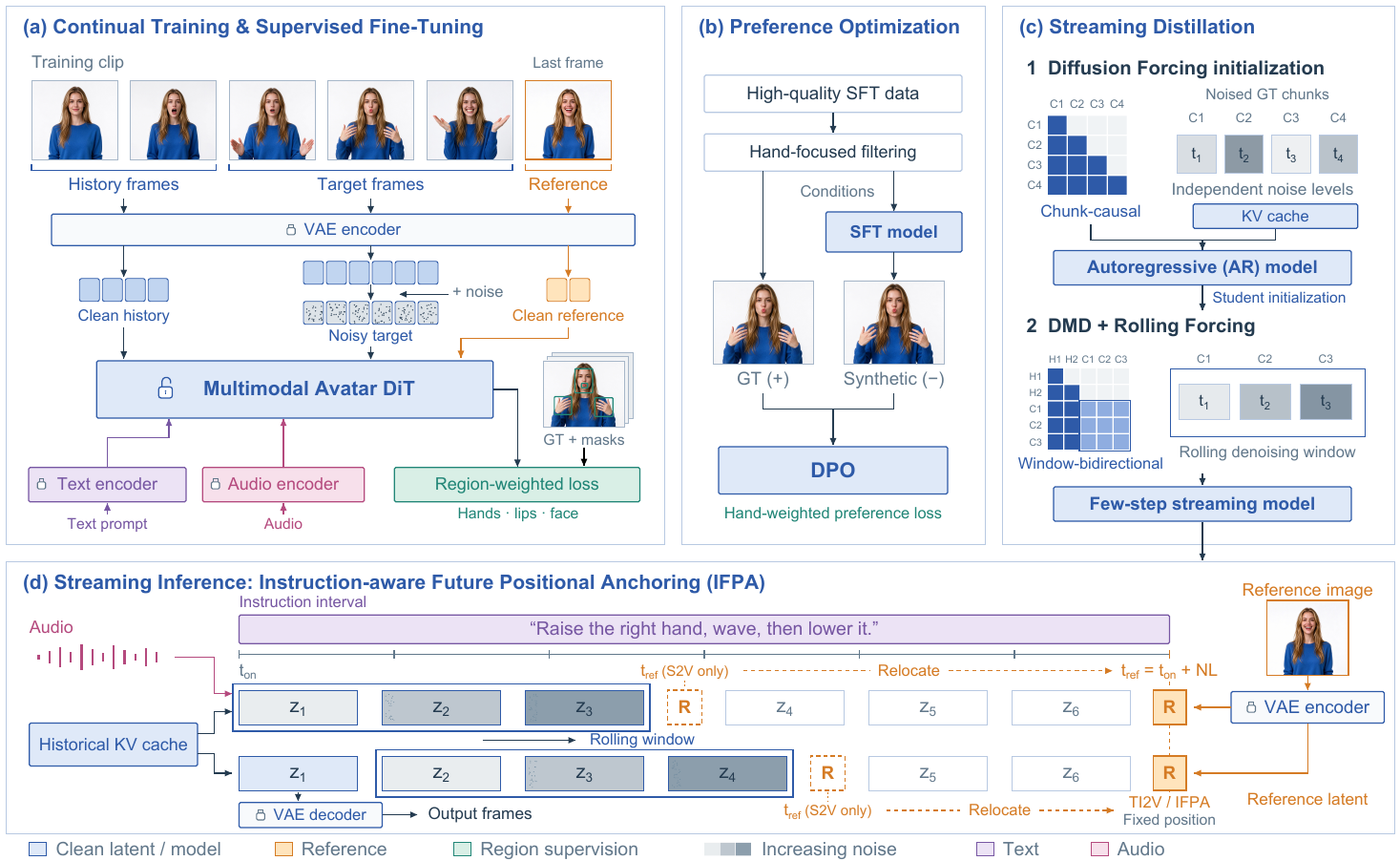}
%   \caption{
% Overview of DofiAvatar's training and inference framework.
% Training consists of 4 stages: CT, SFT, DPO, and distillation.
% During streaming inference, the model supports multimodal inputs and adjusts
% the reference image's temporal RoPE position according to the input conditions.
% }
\caption{
\textbf{Overview of DofiAvatar's training and inference framework.}
Training consists of four stages: CT, SFT, DPO, and distillation.
CT and SFT use multimodal conditioning and region-weighted
losses.
DPO applies hand-focused data filtering to construct preference pairs from ground-truth videos and synthetic samples.
Streaming distillation first adapts the model for autoregressive
generation through Diffusion Forcing, then combines DMD with
Rolling Forcing for few-step streaming generation.
At inference, the model accepts multimodal inputs and uses IFPA
to adjust the reference image's temporal RoPE position when a motion instruction is provided.
}
  \label{fig:framework}
\end{figure}

\subsection{Data Usage across Training Stages}

%\textbf{Continual Training.}
%We organize the training corpus into low-, medium-, and high-quality subsets using threshold-based selection over multiple quality scores following manual review. Continual training uses the full corpus at 16 FPS with a latent sequence length of 10K, providing broad coverage of subjects, styles, and motions. Here, sequence length refers to the number of latent tokens after VAE encoding and patchification.

\textbf{Continual Training (CT).}
We first use thresholds on multiple quality scores to group the training data by quality, then manually review the higher-quality candidates to finalize the low-, medium-, and high-quality subsets. Continual training uses the full
corpus at 16 FPS with a sequence length of 10K. Throughout
all training stages, we resample high-quality data to
place greater emphasis on these samples. Here, sequence
length refers to the number of latent tokens after VAE
encoding and patchification.

\textbf{Supervised Fine-Tuning (SFT).}
%The high-quality subset undergoes additional manual review to form a curated data pool for SFT. 
SFT uses the medium- and high-quality subsets and increases the sequence length to 30K to further improve visual fidelity, local detail, and motion coherence. A subsequent refinement stage introduces higher-resolution samples at 24 FPS and extends the sequence length to 50K, supporting more detailed spatial and temporal modeling.

\textbf{Direct Preference Optimization (DPO).}
For DPO, we further select clips with visible hands from the high-quality dataset. We prioritize examples with clear hand structure and gestures and filter out overly complex cases, such as clips with frequent hand entry and exit or severe motion blur. We generate synthetic samples under the same conditioning inputs, using the ground-truth clips as positive samples and the generated clips as negative samples. This construction provides a reliable ground-truth target for structural correctness.
%rather than relying solely on relative preferences between generated candidates.

% \textbf{Few-Step and Streaming Distillation.}
% Data strategy to be added.

\textbf{Few-Step and Streaming Distillation.}
We use the same data sources as SFT, selecting samples with longer
audio durations. Reference images are resized to different
resolutions and used together with the audio and text prompts
to condition training rollouts. This setup supports generation
at multiple resolutions and helps maintain quality over longer
video sequences.

% Data strategy to be added.

% \subsection{Multi-Stage Training Data Strategy}
% \textbf{Stage 1: S2V \& TI2V Pre-training}

% \textbf{Stage 2: S2V \& TI2V Continual Training}

% \textbf{Stage 3: S2V \& TI2V SFT}

% \textbf{Stage 4: DPO}

% \textbf{Stage 5: DMD}

\section{Method}\label{sec:arch}

\subsection{Architecture}
DofiAvatar follows the Wan 2.2 S2V architecture to support S2V, TI2V, and
first-last-frame-to-video (FLT2V) generation. The 14B offline
and 5B streaming models share this multimodal design, with
their initialization, training, and inference procedures
described in the following sections.

%DofiAvatar builds on the Wan2.2-S2V architecture, using a shared multimodal backbone to support speech-to-video (S2V), text-image-to-video (TI2V), and first-last-frame-to-video (FLT2V) generation. The same backbone underlies both the offline and streaming variants, whose training and inference procedures are described in the following sections.

\textbf{Multimodal Avatar Diffusion Transformer.}
%DofiAvatar builds on the pretrained video Diffusion Transformer~\cite{peebles2023dit} of Wan 2.1/2.2~\cite{wan2025wan,gao2025wans2v} and extends it to accept audio, text, reference images, and preceding video frames within a shared generation framework. 
DofiAvatar uses a video Diffusion Transformer (DiT)~\cite{peebles2023dit} that
incorporates audio, text, reference images, and history
video frames within a shared generation framework.
Videos are represented in the latent space of a variational autoencoder (VAE)~\cite{kingma2014vae}, where noisy video latents are patchified into tokens for denoising. Text prompts are encoded by T5~\cite{raffel2020t5} and incorporated through cross-attention. For audio conditioning, a frozen Wav2Vec2~\cite{baevski2020wav2vec2} encoder extracts acoustic features, which are temporally aligned and compressed into audio tokens before being injected through frame-wise cross-attention at selected transformer layers. Reference images and preceding frames are VAE-encoded and appended to the visual token sequence, allowing the model to attend jointly to appearance, temporal context, and the video being generated.

% \textbf{Reference and Temporal Context Modeling.}
% We encode reference images and history frames with spatiotemporal rotary positional embeddings (RoPE), placing their tokens within a shared coordinate system. History frames receive temporally ordered positions preceding the current generation window, allowing the model to attend to past motion when synthesizing subsequent frames.

% For reference conditioning, we sample one frame from the last $n$ frames of a video clip and exclude all $n$ frames from the denoising target. The reference receives a temporal position $t_{\mathrm{ref}} = t_{\mathrm{end}} + \Delta$, where $t_{\mathrm{end}}$ denotes the final temporal position of the retained clip and $\Delta$ is a fixed offset. We use the same positioning at inference, allowing the reference to guide appearance from beyond the generation window. This future anchor helps reduce appearance drift across successive generations, while separating it from the target sequence avoids forcing the output to reproduce the reference pose.

% The same positional formulation supports explicit boundary conditioning. For LT2V, we align the reference image's temporal RoPE position with the target video's final frame. Boundary images are encoded independently as single-frame VAE inputs and appended as conditioning tokens. Joint first-and-last-frame conditioning is supported by assigning the corresponding tokens to both temporal boundaries, allowing generated segments to connect with existing video.

\textbf{Reference and Temporal Context Modeling.}
We encode reference images and history frames with spatiotemporal rotary positional embeddings (RoPE)~\cite{su2021roformer}, placing their tokens within a shared coordinate system. History frames receive temporally ordered positions preceding the current generation window, allowing the model to attend to past motion when synthesizing subsequent frames.

For reference conditioning, we use the final frame of each training clip as the reference image and assign its tokens the corresponding RoPE position, $t_{\mathrm{ref}} = t_{\mathrm{end}}^{\mathrm{clip}}$, where $t_{\mathrm{end}}^{\mathrm{clip}}$ denotes the final temporal position of the training clip. At inference, we place the reference at $t_{\mathrm{ref}} = t_{\mathrm{end}}^{\mathrm{win}} + \Delta$, where $t_{\mathrm{end}}^{\mathrm{win}}$ denotes the final temporal position of the current generation window and $\Delta$ is a fixed offset. Placing this appearance anchor beyond the output window helps limit appearance drift across successive generations while giving the model room to develop motion without returning to the reference pose at each window boundary.

The positional formulation also supports FLT2V generation. We assign the first- and last-frame conditioning tokens to the corresponding temporal boundaries, guiding both the starting appearance and the ending state. Each boundary image is VAE-encoded independently as a single frame and appended as conditioning tokens, avoiding the need to construct and encode a padded video spanning the full generation length. This reduces condition-encoding overhead and allows generated segments to connect with existing video.

\subsection{Training}\label{sec:train}

\textbf{Overview.}
We adopt the Wan 2.2 S2V architecture and initialize the DiT
parameters of our 14B and 5B models from Wan 2.1 T2V-14B
and Wan 2.2 TI2V-5B, respectively. We then train DofiAvatar through CT, SFT, preference optimization, and model-specific distillation. These stages progressively improve generation quality before reducing inference cost for offline and streaming deployment. We update the diffusion backbone and conditioning modules while keeping the pretrained text, audio, and VAE encoders frozen. Table~\ref{tab:training_config} summarizes the configurations for the 14B and 5B models.

\textbf{Multistage Training.}
We jointly optimize S2V and TI2V during CT and SFT, following the data curriculum described in Sec.~\ref{sec:data}. We use AdamW~\cite{loshchilov2019adamw} with a weight decay of 0.01 and a cosine learning-rate schedule with 10\% warmup. Stage-specific learning rates and batch sizes are listed in Table~\ref{tab:training_config}. Most training runs are conducted on Huawei Ascend 910B2. Throughout these stages, we apply spatial loss masks to give greater weight to hand and face regions, directing optimization toward local details that can receive insufficient emphasis under a full-frame objective.

\textbf{Preference Optimization.}
Although supervised fine-tuning establishes strong generation capabilities, locally implausible motions can persist, particularly in articulated regions such as the hands. We apply DPO~\cite{rafailov2023dpo,wallace2024diffusiondpo} using the preference pairs described in Sec.~\ref{sec:data}, with increased weighting on hand regions. To stabilize optimization, we introduce an auxiliary SFT loss whose weight adapts to the current DPO gradient scale, balancing preference learning with distribution preservation. We also reduce peak memory through sequential backward passes and shared computation between DPO and SFT. This allows the frozen reference model to run within the same training job rather than as a separate service.

\begin{table*}[t]
\centering
\caption{
\textbf{Training configurations and computational resources.}
At DMD stage, sequence length indicates student/teacher
generation token budgets.
910B denotes the Huawei Ascend 910B2 NPU.
}

\label{tab:training_config}
\setlength{\tabcolsep}{3.5pt}
\renewcommand{\arraystretch}{1.18}
\resizebox{\textwidth}{!}{
\begin{tabular}{l*{11}{c}}
\toprule
\multirow{2}{*}{Configuration}
& \multicolumn{2}{c}{CT}
& \multicolumn{2}{c}{SFT}
& \multicolumn{2}{c}{HR-SFT}
& \multicolumn{2}{c}{DPO}
& \multicolumn{3}{c}{DMD} \\
\cmidrule(lr){2-3}
\cmidrule(lr){4-5}
\cmidrule(lr){6-7}
\cmidrule(lr){8-9}
\cmidrule(lr){10-12}
& 5B & 14B
& 5B & 14B
& 5B & 14B
& 5B & 14B
& 5B-DF & 5B-RF & 14B \\
\midrule
\multicolumn{12}{l}{\textbf{Training Process}} \\
Steps (K)
& 25 & 20
& 25 & 10
& 10 & 10
& 1 & 0.5
& 13 & 6 & 3 \\
Frame Rate
& 16 & 16
& 16 & 16
& 24 & 24
& 24 & 24
& 24 & 24 & 24 \\
Sequence Length (K)
& 10 & 10
& 30 & 30
& 50 & 50
& 50 & 50
& 50 & 25 / 50 & 50 / 100 \\
Batch Size
& 256 & 256
& 256 & 256
& 256 & 96
& 32 & 32
& 192 & 64 & 64 \\
Sequence Parallelism
& 1 & 1
& 1 & 2
& 1 & 8
& 1 & 4
& 1 & 1 & 8 \\
\midrule
\multicolumn{12}{l}{\textbf{Data Distribution}} \\
Tasks
& \multicolumn{2}{c}{S2V / TI2V}
& \multicolumn{2}{c}{S2V / TI2V}
& \multicolumn{2}{c}{S2V / TI2V}
& \multicolumn{2}{c}{S2V / TI2V}
& \multicolumn{3}{c}{S2V / TI2V} \\
Task Sampling Ratio
& \multicolumn{2}{c}{0.8 / 0.2}
& \multicolumn{2}{c}{0.8 / 0.2}
& \multicolumn{2}{c}{0.8 / 0.2}
& \multicolumn{2}{c}{0.8 / 0.2}
& \multicolumn{3}{c}{0.8 / 0.2} \\

\midrule
\multicolumn{12}{l}{\textbf{Optimization}} \\
Trainable Module
& \multicolumn{2}{c}{DiT}
& \multicolumn{2}{c}{DiT}
& \multicolumn{2}{c}{DiT}
& \multicolumn{2}{c}{DiT}
& \multicolumn{3}{c}{DiT} \\
Optimizer
& \multicolumn{2}{c}{AdamW}
& \multicolumn{2}{c}{AdamW}
& \multicolumn{2}{c}{AdamW}
& \multicolumn{2}{c}{AdamW}
& \multicolumn{3}{c}{AdamW} \\
Weight Decay
& \multicolumn{2}{c}{0.01}
& \multicolumn{2}{c}{0.01}
& \multicolumn{2}{c}{0.01}
& \multicolumn{2}{c}{0.01}
& 0.01 & 0.005 & 0.005 \\
Learning Rate
& $2.5{\times}10^{-5}$ & $1.5{\times}10^{-5}$
& $2.5{\times}10^{-5}$ & $1.5{\times}10^{-5}$
& $1.5{\times}10^{-5}$ & $1{\times}10^{-5}$
& \multicolumn{2}{c}{$1{\times}10^{-6}$}
& $1.2{\times}10^{-5}$
& $5{\times}10^{-6}$
& $5{\times}10^{-6}$ \\

\midrule
\multicolumn{12}{l}{\textbf{Training Resources}} \\
Accelerators
& $256{\times}$910B & $256{\times}$910B
& $256{\times}$910B & $512{\times}$910B
& $256{\times}$910B & $768{\times}$910B
& $32{\times}$910B & $128{\times}$910B
& $192{\times}$910B & $64{\times}$910B & $512{\times}$910B \\
Duration (days)
& 3 & 7
& 3 & 3
& 2 & 2
& 1 & 1
& 2 & 3 & 3 \\

\bottomrule
\end{tabular}
}
\end{table*}

\textbf{Few-Step and Streaming Distillation.}
We adopt different distillation strategies for the 14B and 5B models according to their inference costs. For the 14B model, we apply offline Distribution Matching Distillation (DMD)~\cite{yin2024dmd,yin2024dmd2} to reduce the number of denoising steps. A frozen teacher provides the target score estimate, while an auxiliary score model estimates the score of the student's output distribution. The difference between these estimates guides the student toward the teacher distribution. Since streaming inference with the 14B backbone still exceeds our real-time computational budget, we use this model for accelerated offline generation.

For the 5B model, we use Diffusion Forcing (DF)~\cite{chen2024diffusionforcing} adaptation followed by Rolling Forcing (RF)~\cite{liu2026rollingforcing} distillation. %DF converts the pretrained backbone to chunk-wise causal attention while keeping attention within each chunk bidirectional. 
Starting from the model after preference optimization,
DF introduces chunk-wise causal attention and keep bidirectional attention within each chunk.
We also equip the model with key-value (KV) caching to reuse historical representations during streaming generation. Independently sampled noise levels across chunks train the model to denoise under heterogeneous temporal context. This adaptation provides an initialization for RF without requiring a separate ODE regression stage.

RF distillation builds on this initialization by optimizing the student under rolling generation with self-generated historical context. Within the active window, chunks at different noise levels are jointly refined through bidirectional attention. Distribution matching guides the student toward the teacher's output distribution under a few-step sampling schedule. Training on its own generated history also exposes the model to the errors encountered at inference, helping reduce their accumulation during continuous synthesis. we also use an auxiliary adversarial loss~\cite{yin2024dmd2} to improve the visual fidelity
of few-step generation.

\subsection{Inference}\label{sec:inference}
\textbf{Offline Inference.}
The DMD-distilled 14B model generates long videos segment by segment, jointly denoising each segment with a few-step schedule and bidirectional attention. After generation, we carry the trailing video latents forward as clean history for the next segment, providing temporal context without regenerating earlier content. These history latents are also included during VAE decoding, but only newly generated frames are added to the output. Repeating this process extends generation beyond a single segment while maintaining motion continuity across segment boundaries.

\textbf{Streaming Inference.}
At real-time inference, DofiAvatar generates video incrementally from incoming audio and text instructions. The reference image is encoded once, and its latent representation is reused across generation steps. Incoming audio features are aligned with the output frames and supplied to the rolling denoising window, alongside the current text conditions and cached historical context. As the window advances, completed chunks are decoded and emitted while new noisy chunks are introduced. KV caching avoids repeated computation of historical representations, and a bounded context window controls memory use over long sequences. Text instructions can be updated during generation to guide subsequent motion without restarting the stream.

\textbf{Instruction-aware Future Positional Anchoring (IFPA).}
For streaming generation, we further adapt the reference positioning described in Sec.~\ref{sec:arch} to support motion instructions that span multiple chunks. Placing the reference anchor immediately beyond each chunk can repeatedly pull the motion toward the reference pose, interrupting actions before they are complete. Instead, we position the anchor at the end of the instruction's intended execution interval. For an instruction activated at temporal position $t_{\mathrm{on}}$ and lasting $N$ chunks, the reference latent receives the temporal RoPE position
$t_{\mathrm{ref}} = t_{\mathrm{on}} + NL$,
where $L$ denotes the chunk length in latent temporal positions. This position stays fixed while the instruction is active, allowing the motion to develop across chunks without repeatedly converging toward the reference pose. The reference continues to provide appearance guidance, balancing identity consistency with sustained instruction following.

\section{Infrastructure}
\subsection{Training Infrastructure}
We develop DofiAvatar by extending VeOmni~\cite{ma2025veomni} into a unified training framework for long-form speech-driven video generation. 
%
%Our extensions support diverse diffusion model training paradigms, including PT, SFT, CPT, causal ODE regression, and DMD/GAN-based training. 
%
The distributed training infrastructure integrates FSDP~\cite{zhao2023fsdp}, Ulysses sequence parallelism~\cite{jacobs2023ulysses}, BF16 mixed precision, gradient checkpointing~\cite{chen2016checkpointing}, and activation offloading. We further incorporate avatar-specific functionalities, including audio and history conditioning, keypoint-based hand/lip/face supervision, frame-rate validation, and temporal RoPE scaling for high-frame-rate training. Exponential moving average (EMA) weights are also maintained during training and used for evaluation.

%% We develop DofiAvatar on top of the open-source VeOmni framework, providing a shared codebase for model training, inference, and evaluation. Most training runs are conducted on Huawei Ascend accelerators. We combine Fully Sharded Data Parallel (FSDP), Ulysses sequence parallelism, and BF16 mixed-precision training, with gradient checkpointing and optional activation offloading to accommodate long video sequences. Exponential moving average (EMA) weights are used for training and evaluation stages.

%% To improve memory and communication efficiency, we adjust the distributed configuration to the model size and sequence length. FSDP wrapping is refined for the audio-conditioning modules to avoid an oversized root parameter group and reduce peak memory during parameter gathering. In sequence-parallel attention, we pack Q, K, and V together before exchanging them across devices, replacing three separate all-to-all operations with a single collective. We also support device-resident sharded EMA updates, avoiding repeated transfers of model parameters to the host when sufficient accelerator memory is available.

\textbf{Training Optimization on Ascend 910B.} To improve training efficiency on Ascend 910B NPUs, we optimize the training pipeline from three perspectives. First, we introduce sequence parallelism to accommodate longer video sequences while reducing per-device activation memory without altering the training objective. Second, we optimize distributed communication by eliminating redundant collective operations and consolidating scalar metric reductions. Third, we accelerate computation with NPU-optimized kernels, including native FlashAttention~\cite{dao2022flashattention}, fused RoPE operators, and efficient normalization kernels such as RMSNorm~\cite{zhang2019rmsnorm}. With these optimizations, SFT throughput on Ascend 910B reaches approximately $1.86\times$ that of the original implementation on the same hardware.

\textbf{Memory-Efficient DMD Training.} Building upon the optimized training infrastructure, we further adapt DMD-based training to Ascend 910B NPUs. Unlike conventional CT/SFT training, DMD involves alternating generator and critic optimization with chunked rollouts, introducing additional memory and synchronization challenges. To address these challenges, we combine fully sharded training, activation offloading, and phase-aware memory management. Fully sharded training reduces the memory footprint of model parameters, gradients, and optimizer states, while activation offloading further alleviates peak memory consumption. In addition, phase-aware offloading coordinates memory transfers across different training phases while preserving gradient computation and FSDP collective ordering. These optimizations enable memory-efficient DMD training on Ascend 910B without modifying the underlying training objective.

\begin{figure}
    \centering
    \includegraphics[width=1\linewidth]{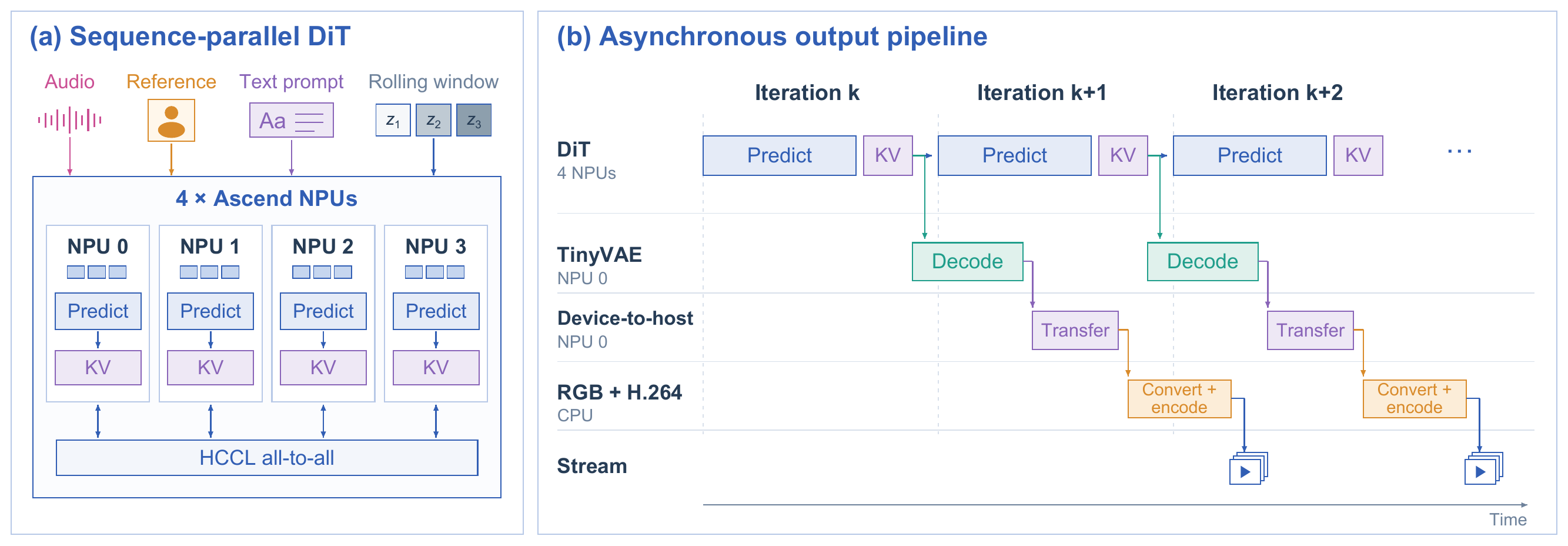}
    \caption{\textbf{Overview of DofiAvatar's parallel streaming inference pipeline.}
DiT prediction and clean-x0/KV updates execute across 4 NPUs
using sequence parallelism. Asynchronous scheduling allows completed
output groups to proceed through TinyVAE decoding, device-to-host
transfer, CPU RGB conversion, and H.264 encoding while subsequent
rolling iterations advance. HCCL denotes the Huawei Collective Communication Library \cite{huawei_hccl}, which provides all-to-all communication across Ascend NPUs.}
    \label{fig:DofiAvatar_inference_pipeline}
\end{figure}

\subsection{Inference Acceleration}
Few-step distillation reduces the number of denoising steps,
but efficient streaming also requires reducing the cost of each
step and decoding completed chunks promptly. We therefore
optimize the inference pipeline on Ascend NPUs, reducing
redundant computation and communication while reusing conditions
and historical states across generation steps. For higher-resolution
generation, we further distribute DiT computation across multiple
devices. These optimizations complement the model-level
improvements to support low-cost, real-time deployment.

Unless otherwise specified, we report acceleration gains as
reductions in service-side real-time factor (RTF) over a complete
generation request, excluding model initialization, network
transmission, and client playback. Each optimization is evaluated
against its corresponding baseline, so the reported gains are
not additive.

\textbf{Sequence-Parallel DiT Execution.}
Higher-resolution generation introduces more video tokens,
increasing the computation required at each denoising step.
To reduce this latency, we use Ulysses-style sequence parallelism
to distribute DiT execution across 4 Ascend NPUs, as shown
in Figure~\ref{fig:DofiAvatar_inference_pipeline}(a).
Each device processes a subset of video tokens. During
self-attention, all-to-all communication redistributes these
tokens across attention heads, allowing each head to attend
to the full sequence. Historical keys and values are partitioned
across the corresponding heads to support KV reuse during
streaming generation. The attention outputs are then returned
to their sequence partitions for subsequent computation.
Compared with single-device execution, this four-device
configuration reduces service-side RTF by 55.37\%.

\textbf{Sequence-Local Computation.}
Sequence parallelism reduces per-device computation, but gathering
the full sequence outside self-attention can introduce unnecessary
communication and repeated work. Unlike self-attention, text
cross-attention and feed-forward layers can process each video-token
position independently. We therefore execute these layers directly
on each device's local sequence partition, preserving the original
normalization and gating operations. This avoids gathering the
full video sequence and computing outputs that are subsequently
discarded. Separate ablations show service-side RTF reductions
of 23.98\% for local feed-forward execution and 12.81\% for
local text cross-attention.

\textbf{Communication-Aware Audio Injection.}
Audio condition is used to guide lip synchronization and facial movements. Under sequence
parallelism, gathering the updates produced by audio-conditioning
modules introduces additional communication. We instead compute
these updates locally and add them directly to the corresponding
video-token features wherever the layout permits. Subsequent
all-to-all exchanges in the backbone carry the updated features,
avoiding separate gathering of the audio-conditioned updates.
Compared with explicit gathering, this local computation and
communication reuse scheme reduces RTF by 40.60\%.

\textbf{Condition and Positional Representation Reuse.}
Streaming generation repeatedly uses the same reference image
and often retains an instruction across multiple chunks.
Recomputing these conditions at every step adds unnecessary
overhead. We pre-encode registered reference and motion images
and reuse their latents during generation. Text cross-attention
keys and values are cached separately for each layer and updated
only when the text condition changes. We also reuse RoPE
representations indexed by position, together with sequence length
and attention mask metadata, to reduce repeated input preparation.
Together, image latent reuse and RoPE reuse reduce RTF by 14.51\% and 16.36\%,
respectively.

\textbf{Stateful Incremental Decoding.}
To support continuous video output, we incrementally decode
fully denoised latent chunks produced by the rolling window. We use a
lightweight TinyVAE \cite{BoerBohan2025TAEHV} decoder that retains temporal states across
chunks. Each new chunk is decoded using this stored context,
avoiding repeated decoding of the generated latent history.
Compared with decoding the full history and retaining only
the current output frames, temporal-state reuse reduces
service-side RTF by 57.60\%.

\textbf{Asynchronous Output Pipeline.}
Incremental decoding makes completed chunks available throughout
generation, but processing each chunk synchronously would delay
subsequent DiT iterations. We therefore use an asynchronous
output pipeline, as shown in Figure~\ref{fig:DofiAvatar_inference_pipeline}(b).
Completed latent chunks are decoded by TinyVAE on NPU~0,
transferred to the CPU, and converted to RGB frames for H.264
encoding. These output stages overlap with subsequent DiT
prediction and KV-cache updates, allowing generation to continue
while earlier chunks are prepared for delivery.
Table~\ref{tab:latency} reports the mean time spent
in each module per 8-frame output group under the evaluated
4-NPU configuration. DiT prediction and KV-cache updates
account for the largest measured module cost, while asynchronous
scheduling overlaps output processing with ongoing generation.
Since these stages overlap, their individual times do not
sum to the end-to-end processing time.

\begin{table*}[t]
\centering
\setlength{\tabcolsep}{8pt}
\renewcommand{\arraystretch}{1.15}
\small

\resizebox{\textwidth}{!}{%
\begin{tabular}{cccccc}
\toprule
Audio Encoding & DiT Prediction & KV Refresh
& TinyVAE Decoding & D2H Transfer & RGB + H.264 Encoding \\
\midrule
22.23 & 271.26 & 136.90 & 29.97 & 3.45 & 80.28 \\
\bottomrule
\end{tabular}%
}

\caption{
\textbf{Inference time breakdown per eight-frame output group (ms).}
Measurements are averaged over 42 steady-state output groups
on rank~0, using the BF16 5B model on 4 Ascend 910B2C NPUs
at $704\times1280$ resolution.
KV refresh updates the cache with clean historical representations,
and D2H denotes device-to-host transfer.
Because asynchronous stages overlap, module times do not sum
to the end-to-end processing time.
}
\label{tab:latency}
\end{table*}

\section{Evaluation}\label{sec:eval}

\subsection{Setting}

% \textbf{Evaluation Datasets.}
% We evaluate DofiAvatar on two public benchmarks, HDTF and EMTD, together with six in-house evaluation sets. HDTF focuses on talking-head generation, while EMTD includes expressive speech and accompanying body movements. Five in-house sets assess S2V generation across short-form live scenarios ($\sim$5--20\,s), long-form live scenarios ($\sim$4\,min), singing, virtual humans, and virtual animals. We also construct an in-house TI2V evaluation set to assess the model's ability to follow text instructions and generate the corresponding body movements.

% \textbf{Evaluation Metrics.}
% We report FID and FVD for image and video distribution quality, SSIM and PSNR for reconstruction similarity, and CSIM for identity consistency. E-FID, IQA, and ASE assess facial expression, image quality, and aesthetics, respectively, while Sync-C and Sync-D measure lip synchronization. For hand evaluation, HKC reflects hand quality through detection confidence, and HKV measures motion richness through the temporal variation of hand keypoint coordinates. The Overall score is computed as a weighted combination of the individual metrics. Table~\ref{tab:emtd_results} and Table~\ref{tab:hdtf_results} report the full results on EMTD and HDTF, respectively. Table~\ref{tab:inhouse_results} summarizes the Overall scores on all six in-house evaluation sets.

\begin{table*}[t]
\centering
\caption{
\textbf{Inference efficiency and deployment cost comparison.}
RTF is the ratio of wall-clock inference time to generated video duration;
values below 1 indicate generation faster than playback.
Cost is reported in USD per minute of generated video,
based on official service prices or accelerator rental rates.
``--'' indicates undisclosed information.
DofiAvatar measurements are highlighted in bold.}
%\todo{RTF correctness by taiheng}}
\label{tab:efficiency_comparison}

\setlength{\tabcolsep}{5pt}
\renewcommand{\arraystretch}{1.18}
\small

\resizebox{\textwidth}{!}{
\begin{tabular}{c|l|cccccc}
\hline
\rule[-1.1ex]{0pt}{4.0ex}
Type
& Model
& Params
& Resolution
& FPS
& Hardware
& RTF$\downarrow$
& Cost (USD/min)$\downarrow$ \\
\hline

\multirow{5}{*}{Offline}
% & Seedance-2.0
% & --
% & $1280{\times}720$
% & 24
% & --
% & 32.97
% & 8.50 \\

& HeyGen~\cite{heygen2025avatariv}
& --
& $1920{\times}1080$
& 25
& --
& 3.35
& 3.00 \\

& KlingAvatar~\cite{kling2025avatar2}
& --
& $1280{\times}720$
& 30
& --
& 16.06
& 1.00 \\

& OmniHuman 1.5~\cite{jiang2025omnihuman15}
& --
& $1248{\times}704$
& 25
& --
& 41.07
& 8.00 \\

& LongCat-Video-Avatar-1.5~\cite{longcat2026avatar15}
& 14B
& $832{\times}480$
& 25
& $8{\times}$GPUs
& 6.25
& 0.50 \\

& DofiAvatar-14B (Ours)
& 14B
& $1280{\times}720$
& 24
& $8{\times}$910B4
& \textbf{8.80}
& \textbf{0.35} \\
\hline

\multirow{6}{*}{Real-Time}
& LiveTalk~\cite{chern2025livetalk}
& 1.3B
& $832{\times}480$
& 16
& $1{\times}$GPU
& 3.02
& 0.030 \\

& Live Avatar~\cite{huang2025liveavatar}
& 14B
& $720{\times}400$
& 16
& $1{\times}$GPU
& 8.67
& 0.090 \\

& SoulX~\cite{shen2025soulxflashtalk}
& 14B
& $720{\times}416$
& 25
& $1{\times}$GPU
& 17.00
& 0.170 \\

& FlowAct-r1~\cite{wang2026flowact}
& 30B
& $864{\times}480$
& 25
& $1{\times}$910B4
& $\sim$8.00
& 0.040 \\

& DofiAvatar-5B (Ours)
& 5B
& $832{\times}480$
& 24
& $1{\times}$910B4
& \textbf{0.85}
& \textbf{0.005} \\

& DofiAvatar-5B (Ours)
& 5B
& $1280{\times}704$
& 24
& $4{\times}$910B4
& \textbf{0.98}
& \textbf{0.020} \\
\hline
\end{tabular}
}
\end{table*}

\begin{table*}[t]
\centering
\caption{\textbf{Quantitative comparison of S2V generation on the EMTD dataset.}}
\label{tab:emtd_results}

\setlength{\tabcolsep}{3.2pt}
\renewcommand{\arraystretch}{1.15}
\scriptsize

\resizebox{\textwidth}{!}{
\begin{tabular}{c|l|*{13}{c}}
\hline
\rule[-1.1ex]{0pt}{4.0ex}
Type
& Model
& Overall$\uparrow$
& FID$\downarrow$
& FVD$\downarrow$
& SSIM$\uparrow$
& PSNR$\uparrow$
& CSIM$\uparrow$
& E-FID$\downarrow$
& IQA$\uparrow$
& ASE$\uparrow$
& Sync-C$\uparrow$
& Sync-D$\downarrow$
& HKC$\uparrow$
& HKV$\uparrow$ \\
\hline

\multirow{5}{*}{Offline}
& HeyGen~\cite{heygen2025avatariv}
& 5.556 & 32.291 & 541.097 & 0.837 & 19.878
& 0.815 & 0.908 & 4.770 & 3.067
& 8.391 & 2.000 & 0.759 & 0.126 \\

& KlingAvatar~\cite{kling2025avatar2}
& 5.343 & 35.454 & 564.387 & 0.801 & 19.258
& 0.834 & 0.916 & 4.780 & 3.101
& 7.008 & 0.200 & 0.808 & 0.038 \\

& OmniHuman 1.5~\cite{jiang2025omnihuman15}
& 4.771 & 52.790 & 630.927 & 0.676 & 15.925
& 0.706 & 2.896 & 4.856 & 3.153
& 7.249 & 2.200 & 0.767 & 0.138  \\

& LongCat-Video-Avatar-1.5~\cite{longcat2026avatar15}
& 5.231 & 42.858 & 608.988 & 0.732 & 17.830
& 0.648 & 2.381 & 4.800 & 3.237
& 8.818 & 2.000 & 0.798 & 0.142  \\

& DofiAvatar-14B (Ours)
& 5.688 & 25.068 & 512.925 & 0.838 & 19.876
& 0.813 & 1.019 & 4.862 & 3.173
& 8.647 & 0.667 & 0.752 & 0.133\\
\hline

\multirow{6}{*}{Real-Time}
& LiveTalk~\cite{chern2025livetalk}
& 3.460 & 41.076 & 564.150 & 0.830 & 19.972
& 0.627 & 2.803 & 4.659 & 3.010
& 3.202 & 3.500 & 0.666 & 0.167 \\

& Live Avatar~\cite{huang2025liveavatar}
& 4.501 & 29.173 & 537.776 & 0.828 & 19.490
& 0.646 & 1.249 & 4.501 & 2.887
& 5.306 & 5.818 & 0.788 & 0.096 \\

& SoulX~\cite{shen2025soulxflashtalk}
& 3.926 & 175.280 & 1422.595 & 0.494 & 9.842
& 0.857 & 9.300 & 4.191 & 2.589
& 8.648 & 0.867 & 0.684 & 0.118 \\

& FlowAct-r1~\cite{wang2026flowact}
& 5.025 & 35.243 & 614.448 & 0.698 & 17.162
& 0.700 & 1.859 & 4.615 & 3.043
& 7.599 & 1.143 & 0.791 & 0.096 \\

& DofiAvatar-5B (Ours)
& 5.452 & 28.521 & 470.534 & 0.811 & 19.300
& 0.751 & 1.608 & 4.824 & 3.180
& 8.294 & 1.267 & 0.779 & 0.131 \\
\hline
\end{tabular}
}
\end{table*}

\begin{table*}[t]
\centering
\caption{\textbf{Quantitative comparison of S2V generation on the HDTF dataset.}}
\label{tab:hdtf_results}

\setlength{\tabcolsep}{3.2pt}
\renewcommand{\arraystretch}{1.15}
\scriptsize

\resizebox{\textwidth}{!}{
\begin{tabular}{c|l|*{11}{c}}
\hline
\rule[-1.1ex]{0pt}{4.0ex}
Type
& Model
& Overall$\uparrow$
& FID$\downarrow$
& FVD$\downarrow$
& SSIM$\uparrow$
& PSNR$\uparrow$
& CSIM$\uparrow$
& E-FID$\downarrow$
& IQA$\uparrow$
& ASE$\uparrow$
& Sync-C$\uparrow$
& Sync-D$\downarrow$ \\
\hline

\multirow{5}{*}{Offline}
& HeyGen~\cite{heygen2025avatariv}
& 4.668 & 17.171 & 228.215 & 0.749 & 20.544
& 0.892 & 0.530 & 3.866 & 2.386
& 8.390 & 1.897 \\

& KlingAvatar~\cite{kling2025avatar2}
& 4.729 & 28.565 & 321.954 & 0.768 & 22.014
& 0.930 & 0.362 & 4.223 & 2.751
& 7.597 & 0.586 \\

& OmniHuman 1.5~\cite{jiang2025omnihuman15}
& 4.413 & 21.068 & 302.128 & 0.691 & 18.858
& 0.835 & 0.506 & 3.954 & 2.501
& 7.645 & 1.241 \\

& LongCat-Video-Avatar-1.5~\cite{longcat2026avatar15}
& 4.418 & 29.441 & 400.696 & 0.625 & 17.784
& 0.837 & 1.172 & 3.970 & 2.589
& 8.659 & 2.000 \\

& DofiAvatar-14B (Ours)
& 4.843 & 17.902 & 242.417 & 0.759 & 21.159
& 0.890 & 0.527 & 4.164 & 2.673
& 8.661 & 1.000 \\
\hline

\multirow{6}{*}{Real-Time}
& LiveTalk~\cite{chern2025livetalk}
& 3.598 & 15.975 & 237.091 & 0.770 & 22.161
& 0.864 & 0.611 & 4.054 & 2.613
& 3.212 & 3.724 \\

& Live Avatar~\cite{huang2025liveavatar}
& 3.968 & 18.605 & 270.456 & 0.756 & 21.339
& 0.865 & 1.111 & 4.054 & 2.590
& 6.044 & 5.931 \\

& SoulX~\cite{shen2025soulxflashtalk}
& 3.357 & 122.154 & 1280.352 & 0.484 & 11.658
& 0.913 & 7.317 & 3.668 & 2.172
& 8.247 & 0.483 \\

& FlowAct-r1~\cite{wang2026flowact}
& 4.603 & 17.348 & 258.345 & 0.766 & 21.919
& 0.912 & 0.504 & 3.843 & 2.406
& 7.407 & 0.517 \\

& DofiAvatar-5B (Ours)
& 4.714 & 19.462 & 251.062 & 0.746 & 21.010
& 0.886 & 0.577 & 4.112 & 2.670
& 8.276 & 1.379 \\
\hline
\end{tabular}
}
\end{table*}

\textbf{Evaluation Datasets.}
For S2V, we evaluate on two public benchmarks, HDTF~\cite{zhang2021hdtf} and EMTD~\cite{meng2025echomimicv2}, together with five in-house evaluation sets. HDTF focuses on talking-head generation and EMTD includes expressive speech and accompanying body movements. The in-house sets include short-form ($\sim$5--20\,s) and long-form ($\sim$4\,min) talking videos, singing, virtual humans, and virtual animals. %
For TI2V, we construct a unified evaluation set using motion prompts from InterBench~\cite{tang2025gamecraft2}, VBench~\cite{zheng2025vbench2}, and prompts covering complementary motion scenarios. 
We then generate corresponding reference images with Seedream 3.0~\cite{gao2025seedream3}, forming image--text pairs for video generation. This set assesses instruction following across diverse actions and motion sequences.

\textbf{Evaluation Metrics.}
For S2V, we report FID~\cite{heusel2017fid} and FVD~\cite{unterthiner2018fvd} for image and video distribution quality, SSIM~\cite{wang2004ssim} and PSNR for reconstruction similarity, and CSIM~\cite{meng2025echomimicv2} for identity consistency. E-FID~\cite{meng2025echomimicv2}, IQA, and ASE assess facial expression, image quality, and aesthetics, respectively, while Sync-C and Sync-D~\cite{chung2016syncnet} measure lip synchronization. For hand evaluation, HKC \cite{lin2025cyberhost} reflects hand quality through detection confidence, and HKV \cite{lin2025cyberhost} measures motion richness through the temporal variation of hand keypoint coordinates~\cite{meng2025echomimicv2}. The S2V Overall score is computed as a weighted combination of the individual metrics. 
For TI2V, we assess action matching (AM), action order adherence (AO), and action naturalness (AN), measuring whether the requested actions are performed, follow the specified order, and exhibit natural motion without obvious physical or structural artifacts. We use Doubao-Seed-1.6~\cite{bytedance2025seed16} as the VLM evaluator to score each dimension independently with binary judgments.

\begin{table*}[t]
\centering
\caption{
\textbf{Overall scores on 5 in-house S2V evaluation sets.}
``--'' indicates an unsupported setting or an unavailable result.
$^\dagger$ OmniHuman 1.5 is evaluated using the first 15 seconds
of audio due to its generation length limit.
}
\label{tab:inhouse_results}
\setlength{\tabcolsep}{7pt}
\renewcommand{\arraystretch}{1.18}

\resizebox{\textwidth}{!}{
\begin{tabular}{c|l|ccccc}
\hline
\rule[-1.1ex]{0pt}{4.0ex}
Type
& Model
& Talking-Short$\uparrow$
& Talking-Long$\uparrow$
& Singing$\uparrow$
& Virtual-Human$\uparrow$
& Virtual-Animal$\uparrow$ \\
\hline

\multirow{5}{*}{Offline}
& HeyGen~\cite{heygen2025avatariv}
& \textbf{4.196} & \textbf{4.615} & 4.213 & 3.524 & -- \\

& KlingAvatar~\cite{kling2025avatar2}
& 3.814 & 4.268 & 4.070 & 3.360 & 2.766 \\

& OmniHuman 1.5~\cite{jiang2025omnihuman15}$^\dagger$
& 3.836 & 3.830 & 4.072 & 3.373 & 2.620 \\

& LongCat-Video-Avatar-1.5~\cite{longcat2026avatar15}
& 3.949 & 3.694 & 4.173 & 3.096 & 2.505 \\

& DofiAvatar-14B (Ours)
& 4.195
& 4.444
& \textbf{4.450}
& \textbf{3.626}
& \textbf{3.236} \\
\hline

\multirow{5}{*}{Real-Time}
& LiveTalk~\cite{chern2025livetalk}
& 2.782 & 2.489 & 3.377 & 3.283 & 2.811 \\

& Live Avatar~\cite{huang2025liveavatar}
& 3.595 & 3.724 & 3.826 & 3.236 & \textbf{2.828} \\

& SoulX~\cite{shen2025soulxflashtalk}
& 4.003 & 4.230 & 3.306 & 3.095 & 2.473 \\

& FlowAct-r1~\cite{wang2026flowact}
& 3.833 & 4.112 & -- & -- & -- \\

& DofiAvatar-5B (Ours)
& \textbf{4.125}
& \textbf{4.287}
& \textbf{4.261}
& \textbf{3.393}
& 2.708 \\
\hline
\end{tabular}
}
\end{table*}

\begin{table*}[t]
\centering
\caption{
\textbf{Quantitative comparison on our TI2V evaluation set.}
Best results within each group are shown in bold.
}
\label{tab:ti2v_results}

\setlength{\tabcolsep}{8pt}
\renewcommand{\arraystretch}{1.2}
\small

\resizebox{0.87\textwidth}{!}{
\begin{tabular}{c|l|cccc}
\hline
\rule[-1.1ex]{0pt}{4.0ex}
Type
& Model
& Overall$\uparrow$
& Action Matching$\uparrow$
& Action Order$\uparrow$
& Action Naturalness$\uparrow$ \\
\hline

\multirow{3}{*}{Offline}
& OmniHuman 1.5~\cite{jiang2025omnihuman15}
& \textbf{0.7400} & 0.60 & 0.71 & \textbf{0.91} \\

& LongCat-Video-Avatar-1.5~\cite{longcat2026avatar15}
& 0.5433 & 0.35 & 0.46 & 0.82 \\

& DofiAvatar-14B (Ours)
& 0.7267 & \textbf{0.62} & \textbf{0.72} & 0.84 \\
\hline

\multirow{4}{*}{Real-Time}
& LiveTalk~\cite{chern2025livetalk}
& 0.2667 & 0.09 & 0.16 & 0.55 \\

& Live Avatar~\cite{huang2025liveavatar}
& 0.3933 & 0.16 & 0.27 & 0.75 \\

& SoulX~\cite{shen2025soulxflashtalk}
& 0.4067 & 0.23 & 0.34 & 0.65 \\

& DofiAvatar-5B (Ours)
& \textbf{0.6800} & \textbf{0.53} & \textbf{0.68} & \textbf{0.83} \\
\hline
\end{tabular}
}
\end{table*}

\textbf{Compared Methods.}
%We compare the DMD-distilled DofiAvatar-14B with offline methods including HeyGen~\cite{heygen2025avatariv}, KlingAvatar~\cite{kling2025avatar2}, OmniHuman 1.5, and LongCat-Video-Avatar-1.5~\cite{longcat2026avatar15}. The streaming DofiAvatar-5B is compared with real-time methods including LiveTalk, Live Avatar, SoulX, and FlowAct-r1. For open-source models, we generate results on our evaluation sets using the released code, and closed-source models are evaluated through the official APIs.
%
We evaluate the DMD-distilled DofiAvatar-14B at 720p and compare
it with offline methods including HeyGen~\cite{heygen2025avatariv},
KlingAvatar~\cite{kling2025avatar2}, OmniHuman 1.5 \cite{jiang2025omnihuman15}, and
LongCat-Video-Avatar-1.5~\cite{longcat2026avatar15}.
The streaming DofiAvatar-5B is evaluated at 480p and compared
with real-time methods including LiveTalk \cite{chern2025livetalk}, Live Avatar \cite{huang2025liveavatar}, SoulX \cite{shen2025soulxflashtalk},
and FlowAct-r1 \cite{wang2026flowact}. For open-source models, we generate results on
our evaluation sets using the released code, while closed-source
models are evaluated through their official APIs.

\subsection{Efficiency and Deployment Analysis}

We measure inference efficiency using the real-time factor (RTF),
defined as the wall-clock time required to generate one second of
video. An RTF below 1 indicates generation faster than playback.
Table~\ref{tab:efficiency_comparison} reports RTF, hardware requirements,
and estimated cost per generated video minute. Costs are based on
official service prices or accelerator rental rates.

\textbf{Cost-Efficient Offline Generation.}
DofiAvatar-14B generates $1280{\times}720$ video at 24 FPS with an
RTF of 8.80. Its estimated cost is \$0.35 per video minute, which is the lowest
price among the evaluated offline methods. Compared with
LongCat-Video-Avatar-1.5, it reduces the estimated cost by 30\%
and produces higher-resolution output. Combined with its strong
generation quality, this makes the distilled 14B model a
cost-efficient option for offline use.

\textbf{Affordable Real-Time Generation.}
DofiAvatar-5B achieves an RTF of 0.85 at $832{\times}480$ and 24 FPS
on a single Ascend 910B4 accelerator. Although the compared methods
are designed for real-time generation, none achieves an RTF below 1
in our single-accelerator tests. DofiAvatar-5B is the only evaluated
method to meet real-time throughput under these conditions.
Its estimated cost is \$0.005 per video minute, compared with
\$0.03--\$0.17 for the other real-time configurations. These estimates
correspond to a 6--34-fold cost reduction, exceeding an order of
magnitude relative to Live Avatar and SoulX. At $1280{\times}704$,
DofiAvatar-5B also achieves an RTF of 0.98 on 4 accelerators,
at \$0.02 per video minute. These results show that DofiAvatar-5B combines real-time generation with low deployment cost.

\begin{figure*}[htbp]
\centering
\includegraphics[width=\textwidth]{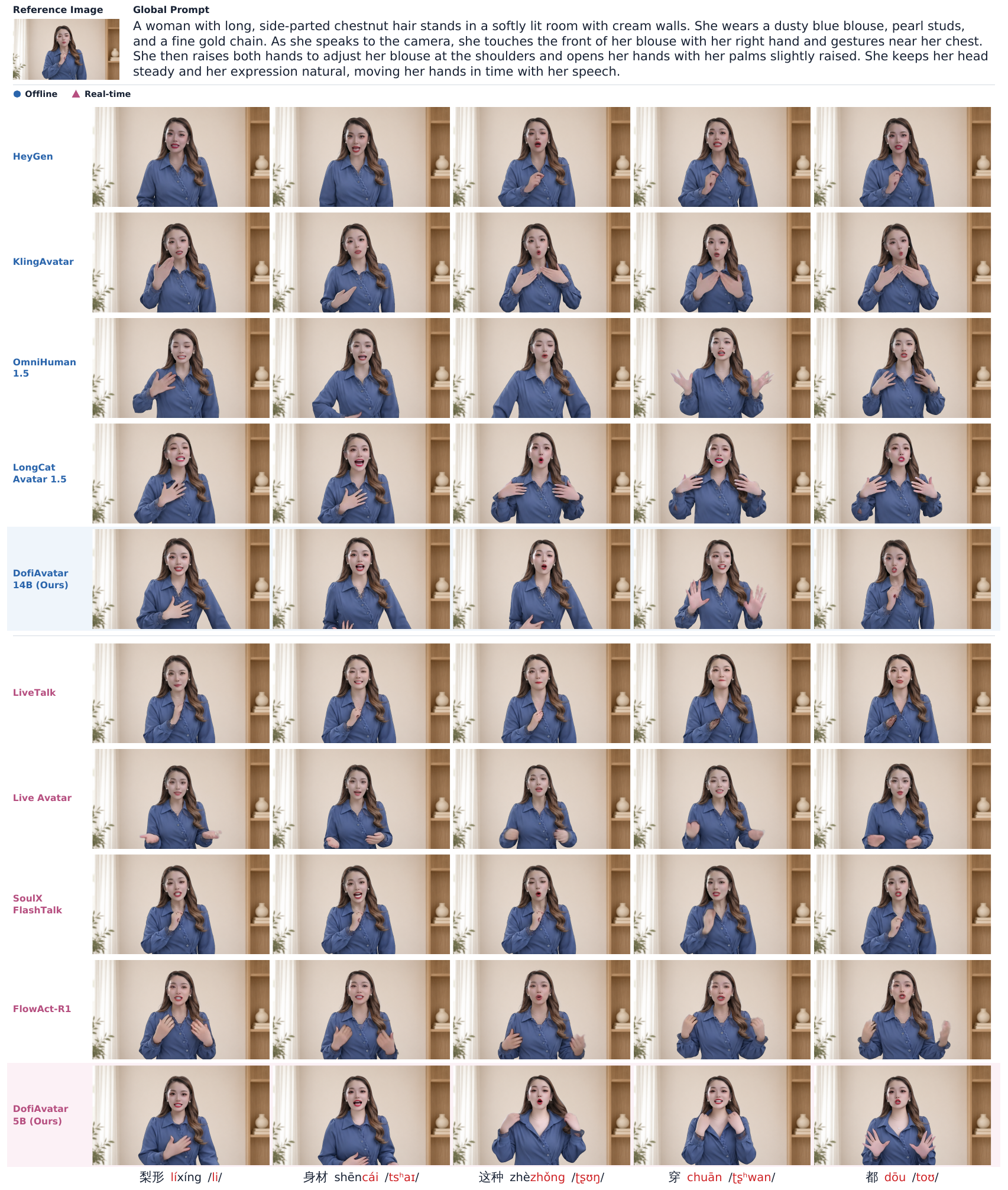}
\caption{
\textbf{Qualitative comparison of offline and real-time talking avatar generation.}
Offline and real-time methods are labeled in blue and magenta, respectively.
We compare lip synchronization, visual fidelity, and gesture generation
under the same reference image, audio, and motion instructions.
The corresponding Mandarin syllables are annotated in Pinyin and the
International Phonetic Alphabet, with the active syllables highlighted in red.
}
\label{fig:qualitative_evaluation}
\end{figure*}

\subsection{Quantitative Results}
We compare DofiAvatar with offline and real-time methods on both S2V and TI2V tasks. Table~\ref{tab:emtd_results} and Table~\ref{tab:hdtf_results} report S2V results on EMTD and HDTF, respectively. Table~\ref{tab:inhouse_results} summarizes the five in-house S2V evaluation sets, and Table~\ref{tab:ti2v_results} presents the TI2V results.

\textbf{Comparison with Offline Methods.}
For S2V, DofiAvatar-14B achieves the highest Overall scores among the evaluated offline methods on EMTD and HDTF, reaching 5.688 and 4.843, respectively. It also ranks first on almost all in-house evaluation sets, demonstrating strong performance across diverse domains.
For TI2V, DofiAvatar-14B achieves an Overall score of 0.7267 with only four denoising steps, approaching OmniHuman 1.5's full-sampling performance of 0.7400. It also leads in action matching and order consistency, showing that few-step generation can preserve strong instruction-following capabilities.

\textbf{Comparison with Real-Time Methods.}
For S2V, DofiAvatar-5B achieves the highest Overall scores in the real-time group on EMTD and HDTF, reaching 5.452 and 4.714, respectively. It also leads on Talking-Short, Talking-Long, Singing, and Virtual-Human, demonstrating broad generation capability under a streaming formulation.
For TI2V, DofiAvatar-5B ranks first across all three dimensions, reaching an Overall score of 0.6800 compared with 0.4067 for the strongest evaluated real-time baseline. These results highlight its ability to combine streaming generation with accurate and natural text-guided motion. Its inference efficiency and deployment cost are examined in the following subsection.

\begin{figure*}[t]
\centering
\includegraphics[width=\textwidth]{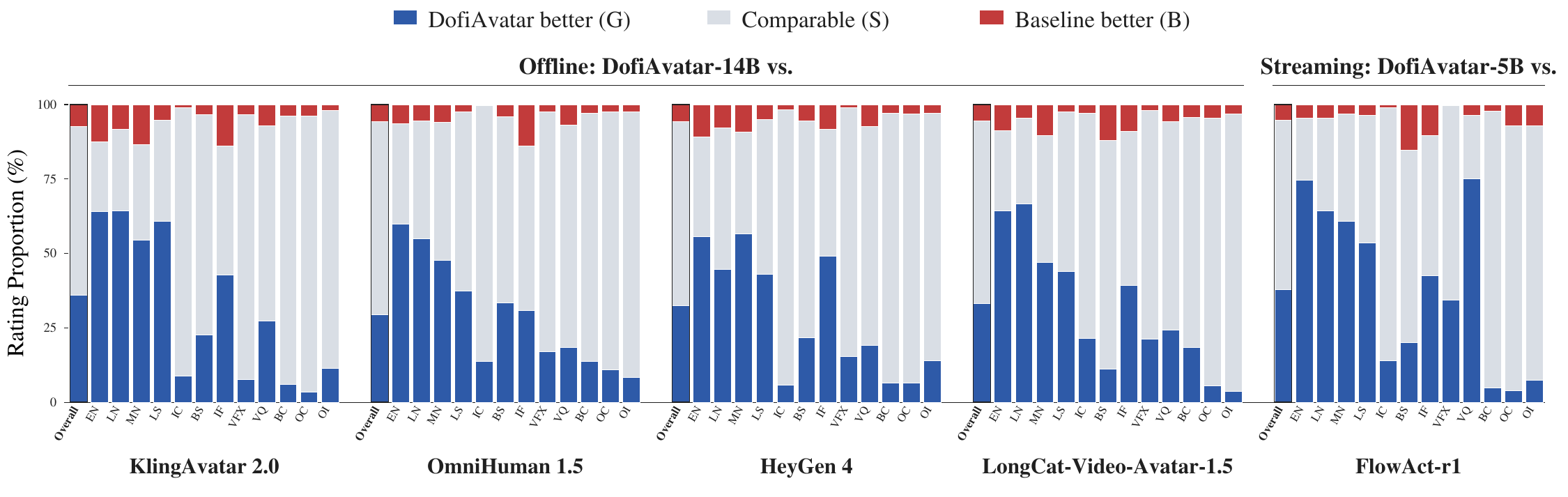}
\caption{
\textbf{Human evaluation through blinded pairwise comparisons.}
Each group reports Overall followed by 12 evaluation dimensions.
EN: expression naturalness;
LN: lip-motion naturalness;
MN: motion naturalness;
LS: lip synchronization;
IC: identity consistency;
BS: body structure;
IF: instruction following;
VFX: text, effects, and logo artifacts;
VQ: visual quality;
BC: background consistency;
OC: object consistency;
OI: object-interaction naturalness.
}
\label{fig:human_evaluation}
\end{figure*}

\begin{table*}[t]
\centering

\makebox[\textwidth][c]{%
% (a) DPO
\begin{minipage}[t]{0.27\textwidth}
\centering
\vspace{0pt}
\setlength{\tabcolsep}{3pt}
\renewcommand{\arraystretch}{1.2}
\small
\resizebox{\linewidth}{!}{%
\begin{tabular}{c|l|ccc}
\hline
Model & Stage & HQ$\uparrow$ & S2V$\uparrow$ & TI2V$\uparrow$ \\
\hline
\multirow{2}{*}{5B}
& SFT & 0.853 & 3.945 & 0.704 \\
& DPO & \textbf{0.914} & \textbf{3.964} & \textbf{0.710} \\
\hline
\multirow{2}{*}{14B}
& SFT & 0.912 & 4.196 & 0.710 \\
& DPO & \textbf{0.941} & \textbf{4.355} & \textbf{0.758} \\
\hline
\end{tabular}%
}
\par\smallskip
{\small (a) Preference optimization.\par}
\end{minipage}%
\hspace{0.02\textwidth}%
% (b) Forcing strategy
\begin{minipage}[t]{0.37\textwidth}
\centering
\vspace{0pt}
\setlength{\tabcolsep}{3pt}
\renewcommand{\arraystretch}{1.2}
\small
\resizebox{\linewidth}{!}{%
\begin{tabular}{l|cccc}
\hline
Method
& TF$\uparrow$
& MS$\uparrow$
& S2V$\uparrow$
& TI2V$\uparrow$ \\
\hline
Self Forcing~\cite{huang2025selfforcing}
& 0.900 & 0.990 & 4.110 & 0.647 \\
Rolling Forcing~\cite{liu2026rollingforcing}
& \textbf{0.912}
& \textbf{0.992}
& \textbf{4.134}
& \textbf{0.680} \\
\hline
\end{tabular}%
}
\par\smallskip
{\small (b) Streaming distillation.\par}
\end{minipage}%
\hspace{0.02\textwidth}%
% (c) IFPA
\begin{minipage}[t]{0.32\textwidth}
\centering
\vspace{0pt}
\setlength{\tabcolsep}{4pt}
\renewcommand{\arraystretch}{1.2}
\small
\resizebox{\linewidth}{!}{%
\begin{tabular}{l|cccc}
\hline
Setting
& Overall$\uparrow$
& AM$\uparrow$
& AO$\uparrow$
& AN$\uparrow$ \\
\hline
w/o IFPA
& 0.5500 & 0.37 & 0.55 & 0.73 \\
w/ IFPA
& \textbf{0.6800}
& \textbf{0.53}
& \textbf{0.68}
& \textbf{0.83} \\
\hline
\end{tabular}%
}
\par\smallskip
{\small (c) Future positional anchoring.\par}
\end{minipage}%
}

\caption{
\textbf{Ablation studies on DPO, streaming distillation, and IFPA.}
(a) DPO improves hand quality (HQ) and Overall scores for both model sizes.
(b) Comparison of Self Forcing and Rolling Forcing on the 5B model.
TF and MS denote temporal flickering and motion smoothness scores.
(c) IFPA is evaluated using action matching (AM), action order adherence (AO),
and action naturalness (AN).
}
\label{tab:ablation_overview}
\end{table*}

\subsection{Qualitative Results}

\textbf{Fine-grained Lip-sync Precision.}
Figure~\ref{fig:qualitative_evaluation} illustrates the differences in lip
movements across Mandarin syllables. In offline generation, DofiAvatar-14B
produces a more pronounced mouth opening for ``c\'{a}i'' than KlingAvatar
and more distinct lip rounding for ``d\={o}u'' than HeyGen.
Similar differences can be observed in real-time generation. For example,
DofiAvatar-5B captures the rounded lip shape of ``zh\v{o}ng'' more accurately
than LiveTalk and Live Avatar. Both models reproduce subtle changes in
mouth shape across different speech sounds.

\textbf{Visual Fidelity and Detail Preservation.}
DofiAvatar preserves the speaker's facial appearance while maintaining
fine visual details during motion. The differences are particularly
noticeable in hand gestures. OmniHuman 1.5 shows visible ghosting around
the fingers as the speaker raises both hands, while LiveTalk and Live Avatar
exhibit hand deformation and blurred fingers in the later frames.
In contrast, both DofiAvatar-14B and DofiAvatar-5B maintain more natural
hand shapes and clearly defined fingers during similar movements.

\textbf{Motion Diversity and Expressiveness.}
Beyond facial animation, DofiAvatar generates varied gestures that reflect
the motion instructions. While HeyGen and SoulX FlashTalk show relatively
limited hand movements, DofiAvatar-14B produces a wider range of gestures,
from touching the chest to raising both hands. In real-time generation,
DofiAvatar-5B closely follows the requested action sequence, touching the
front of the blouse, adjusting the collar with both hands, and finally
opening both palms. These gestures are accompanied by natural changes in
facial expression, making the speaker more expressive throughout the sequence.

\subsection{Human Evaluation}

We conduct blinded pairwise comparisons to assess perceptual quality beyond automatic metrics. For offline generation, the study includes 310 comparisons in total across four baselines. For streaming generation, we conduct 46 comparisons against FlowAct-r1, the strongest real-time baseline on EMTD and HDTF. Model identities are hidden, and video order and left--right placement are randomized. Each comparison is reviewed independently by five annotators. Results are summarized using GSB judgments, indicating whether DofiAvatar is better (G), comparable (S), or worse (B) than the baseline.

Figure~\ref{fig:human_evaluation} shows consistent perceptual advantages for DofiAvatar-14B, with Overall preference margins of 23.8--28.7 percentage points over the offline baselines. The gains are particularly pronounced in expression naturalness, lip-motion naturalness, motion naturalness, and lip synchronization. Together, these results suggest that the model produces more natural facial and body movements that better align with the audio, rather than improving visual appearance alone.
The streaming DofiAvatar-5B achieves an Overall preference margin of 32.8 percentage points against FlowAct-r1. It shows clear advantages in visual quality, natural expressions and movements. These findings indicate that the streaming model maintains strong perceptual quality under continuous generation.

% \begin{figure*}[t]
% \centering
% \includegraphics[width=\textwidth]{fig/dpo_comparison.pdf}
% \caption{
% Qualitative comparison of hand generation with and without DPO. DPO promotes plausible hand shapes and well-defined fingers.
% }
% \label{fig:dpo_comparison}
% \end{figure*}

\begin{figure*}[t]
\centering
\includegraphics[width=\textwidth]{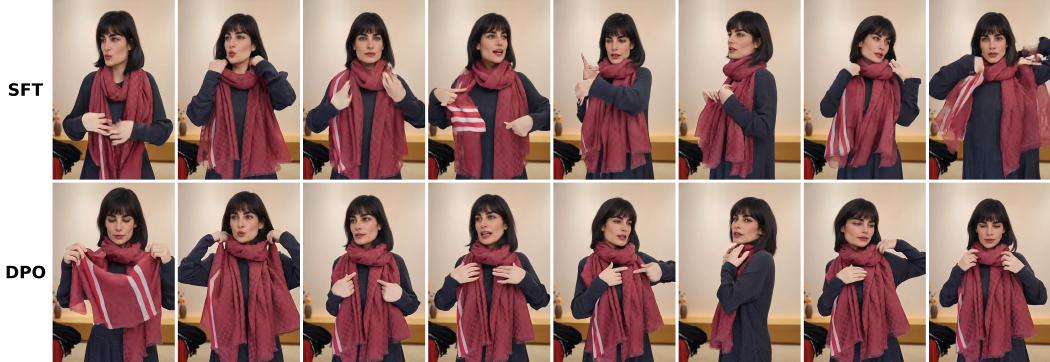}
\caption{
\textbf{Examples generated by DofiAvatar-5B before and after DPO.}
DPO improves hand structure and preserves finger details during interactions with the scarf.
}
\label{fig:dpo_comparison}
\end{figure*}

\begin{figure*}[t]
\centering
\includegraphics[width=0.5\textwidth]{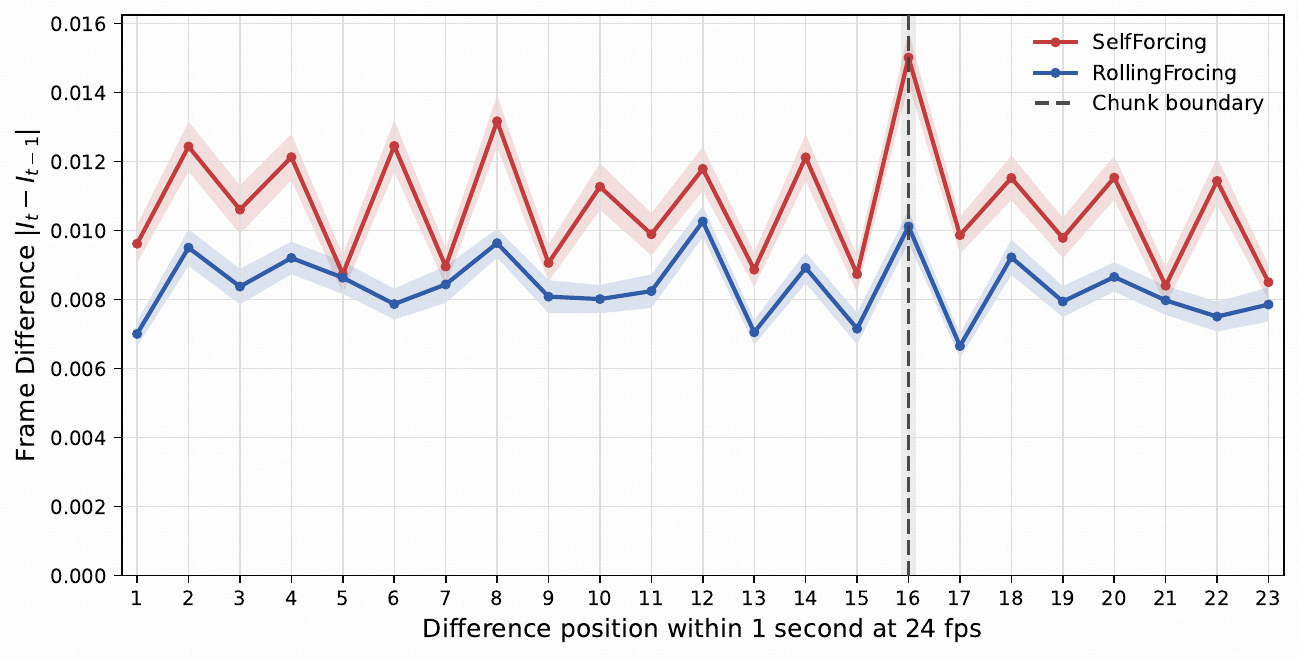}
\caption{
\textbf{Frame-to-frame differences on the TI2V evaluation set, averaged across chunks at aligned frame positions.} The dashed line marks the chunk boundary.
Rolling Forcing reduces the boundary peak observed with
Self Forcing, producing more consistent transitions between chunks.
}
\label{fig:difference_curve}
\end{figure*}

\begin{figure*}[t]
\centering
\includegraphics[width=\textwidth]{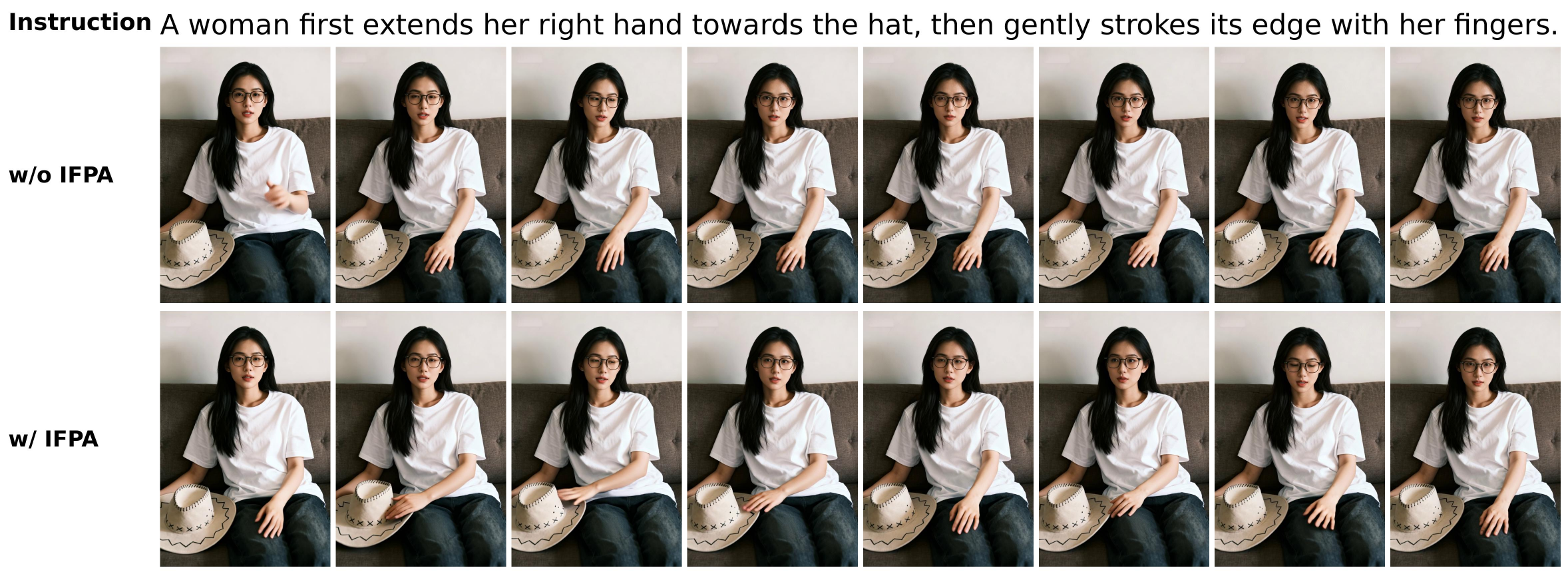}
\caption{\textbf{Ablation of IFPA.} With IFPA, the model correctly follows the given instruction during streaming generation.
}
\label{fig:ifpa}
\end{figure*}

% \begin{table*}[t]
% \centering
% \caption{
% Human evaluation through blinded pairwise comparisons.
% G, S, and B indicate that DofiAvatar is better, comparable,
% or worse than the baseline, respectively.
% The GSB ratio is $(G+S)/(B+S)$.
% The net preference margin is $G-B$, reported in percentage points (pp).
% }
% \label{tab:human_evaluation}

% \setlength{\tabcolsep}{8pt}
% \renewcommand{\arraystretch}{1.2}
% \small

% \resizebox{\textwidth}{!}{
% \begin{tabular}{c|l|ccccc}
% \hline
% \rule[-1.1ex]{0pt}{4.0ex}
% Type
% & Baseline
% & G (\%)
% & S (\%)
% & B (\%)
% & GSB Ratio$\uparrow$
% & Net Margin (pp)$\uparrow$ \\
% \hline

% \multirow{4}{*}{Offline}
% & KlingAvatar 2.0
% & 36.0 & 56.8 & 7.3 & 1.448 & +28.7 \\

% & OmniHuman 1.5
% & 29.4 & 65.0 & 5.6 & 1.337 & +23.8 \\

% & HeyGen 4
% & 32.5 & 61.8 & 5.7 & 1.397 & +26.8 \\

% & LongCat-Video-Avatar-1.5
% & 33.1 & 61.3 & 5.5 & 1.413 & +27.6 \\
% \hline

% Real-Time
% & FlowAct-r1
% & 38.0 & 56.9 & 5.1 & 1.529 & +32.8 \\
% \hline
% \end{tabular}
% }
% \end{table*}

\subsection{Ablation Studies}
\textbf{DPO.}
We evaluate DPO on both the 5B and 14B models, measuring hand quality
with the ViT-based hand-deformation evaluator from VBench-2~\cite{zheng2025vbench2}.
As shown in Table~\ref{tab:ablation_overview}(a), hand quality
improves from 0.853 to 0.914 for the 5B model and from 0.912
to 0.941 for the 14B model. Both models also achieve higher
S2V and TI2V Overall scores. Figure~\ref{fig:dpo_comparison} further
illustrates the improvements in hand quality during hand--object interactions.
Compared with the SFT model, DofiAvatar-5B after DPO maintains more
consistent hand shapes and reduces finger deformation and fusion as
the character holds and adjusts the scarf.

\textbf{Rolling Forcing.}
We compare Rolling Forcing with Self Forcing on the streaming 5B model. Temporal flickering and motion smoothness are measured using the corresponding VBench metrics~\cite{huang2024vbench}. As shown in Table~\ref{tab:ablation_overview}(b), Rolling Forcing raises these scores from 0.900 to 0.912 and from 0.990 to 0.992, respectively. To further examine continuity across chunks, we compute the
mean absolute difference between consecutive frames over the full TI2V evaluation set. We treat each chunk as an evaluation sample and average the differences at aligned
frame positions. As shown in Figure~\ref{fig:difference_curve},
Self Forcing exhibits a pronounced peak at the chunk boundary,
indicating an abrupt visual change. With Rolling Forcing,
the boundary difference remains comparable to variations within chunks. This suggests that jointly refining neighboring chunks improves continuity across generation boundaries.

% \textbf{IFPA.}
% Table~\ref{tab:ablation_overview}(c) examines IFPA strategy on the streaming 5B model.
% The proportional estimates suggest gains across action matching,
% action order adherence, and action naturalness, with Overall
% increasing from 0.55 to 0.68. This trend is consistent with the
% design motivation: placing the reference anchor beyond individual
% chunk boundaries gives the model more room to complete
% instruction-driven motion.

\textbf{IFPA.}
Table~\ref{tab:ablation_overview}(c) compares the streaming 5B
model with and without IFPA. The results show gains
in action matching, action order adherence, and action naturalness,
with Overall increasing from 0.55 to 0.68.
Figure~\ref{fig:ifpa} further shows the effect of IFPA
on instruction following.
Without IFPA, the character returns
to a resting pose without completing the requested interaction.
With IFPA, she reaches toward the hat and strokes its edge,
following the intended action sequence. These results suggest
that positioning the reference anchor beyond individual chunk
boundaries helps the model sustain instruction-driven motion.

% \begin{table*}[t]
% \centering
% \caption{
% Ablation of DPO on the 5B model.
% All entries report Overall scores; higher values are better.
% The better result in each column is shown in bold.
% }
% \label{tab:ablation_dpo}

% \setlength{\tabcolsep}{4pt}
% \renewcommand{\arraystretch}{1.2}
% \small

% \resizebox{\textwidth}{!}{
% \begin{tabular}{l|ccccccc|cc}
% \hline
% \multirow{2}{*}{Training}
% & \multicolumn{7}{c|}{S2V}
% & \multicolumn{2}{c}{TI2V} \\
% \cline{2-10}
% \rule[-1.1ex]{0pt}{4.0ex}
% & EMTD
% & HDTF
% & Live-short
% & Live-long
% & Singing
% & Virtual-Human
% & Virtual-Animal
% & InterBench
% & In-house \\
% \hline

% SFT
% & 5.071
% & 4.567
% & 3.860
% & \textbf{4.133}
% & 4.096
% & 3.200
% & 2.674
% & 0.6600
% & \textbf{0.7267} \\

% SFT + DPO
% & \textbf{5.142}
% & \textbf{4.571}
% & \textbf{3.871}
% & 4.090
% & \textbf{4.185}
% & \textbf{3.206}
% & \textbf{2.694}
% & \textbf{0.7000}
% & 0.7150 \\
% \hline
% \end{tabular}
% }
% \end{table*}

%\subsection{Real-World Applications}

\section{Conclusion and Future Work}\label{sec:conclusion}
We presented DofiAvatar, a multimodal avatar generation framework
for cost-efficient offline and real-time deployment.
By improving generation quality before distillation and combining
streaming training with hardware-specific optimizations,
DofiAvatar reduces inference cost while retaining expressive
audio-driven animation and text-guided motion.
The four-step 14B model provides strong offline performance,
while the streaming 5B model achieves real-time throughput
on a single Ascend accelerator at an estimated cost of
\$0.005 per generated video minute.
Automatic and human evaluations demonstrate the effectiveness
of this approach across diverse subjects and generation settings.
Together, these results show that generation quality and
deployment efficiency can be improved within a shared framework,
making continuous avatar generation more practical.
Future work will focus on maintaining consistency over longer
sequences, improving complex instruction following, and further
reducing the resources required for high-resolution streaming.

\section{Authors}
\textbf{Core Contributors:}
Xulu Zhang$^{\S}$, Yuanhang Li, Taiheng Zhang$^{\dagger}$, Shujie Luo, Huaxin Zhang, Yizhen Shao, Min Chen, Longtao Wang, Junze Yu, Han Zhang

\textbf{Contributors:}
Zhiqi Li, Yan Qiu, Peijie Bu, Yaling Mou, Rui Li,
Jiahua Luo, Xinrui Li

\medskip
{\small
\noindent $^{\dagger}$ Corresponding Authors. \\
%\quad $^{\ddagger}$ Project leaders.\\
$^{\S}$ Xulu Zhang participated during an internship;
affiliated with The Hong Kong Polytechnic University.
}

\bibliographystyle{plainnat}
\bibliography{main}

% \clearpage
% \beginappendix

\end{document}